\documentclass{ieeetj}
\usepackage{cite}
\usepackage{amsmath,amssymb,amsfonts}
\usepackage{graphicx,color}
\usepackage{textcomp}
\usepackage{xcolor}
\usepackage{hyperref}
\hypersetup{hidelinks=true}

\usepackage[ruled,linesnumbered]{algorithm2e}
\usepackage{tabularx}
\usepackage{booktabs}

\def\BibTeX{{\rm B\kern-.05em{\sc i\kern-.025em b}\kern-.08em
    T\kern-.1667em\lower.7ex\hbox{E}\kern-.125emX}}
\AtBeginDocument{\definecolor{tmlcncolor}{cmyk}{0.93,0.59,0.15,0.02}\definecolor{NavyBlue}{RGB}{0,86,125}}

\author{Richard Attfield$^{1,2}$,
Elizabeth Croft$^{1,3}$,
Kavindie Katuwandeniya$^{2}$,
Hashini Senaratne$^{2}$,
Pamela Carreno-Medrano$^{1}$,
and Dana Kuli\'c$^{1,2}$}

\affil{Monash University, Melbourne, Australia}
\affil{CSIRO Robotics, Australia}
\affil{University of Victoria, Victoria, Canada}

\corresp{Corresponding author: Richard Attfield
(rjattfield@gmail.com).}

\authornote{This work has been submitted to the IEEE for
possible publication. Copyright may be transferred
without notice, after which this version may no
longer be accessible.}

\def\OJlogo{}
\def\seclogo{}

\begin{document}

\title{Adaptive Event Detection and Communication for Multi-Robot Supervision}

\begin{abstract}
Supervising multi-robot teams in complex, unstructured environments places high cognitive demands on human operators. A key supervisory responsibility is noticing and responding to mission-relevant events, such as the detection of search targets, hazards, or changes in robot status. Existing supervisory systems typically rely on fixed event definitions and static alerting strategies, limiting their adaptability as mission objectives, environmental conditions, and operator priorities evolve. This paper presents the Semantic Adaptive Event-to-Communication (SAEC) framework, a policy-based approach that integrates language-guided event detection, human-adaptive event definition, semantic event characterisation, and event-dependent communication within a unified supervision pipeline. The framework enables supervisors to introduce and refine event classes during operation, characterises detected events using class-level semantic categories and instance-level descriptors, and maps these characterisations to multimodal notifications designed to support supervisory prioritisation.\smallskip

We evaluate the proposed approach in an outdoor user study inspired by a search-and-rescue scenario, comparing SAEC with a static baseline across two team-size phases. Participants supervised one physically deployed robot alongside up to three additional robots represented by prerecorded data collected during earlier physical runs in the same environment. The results show that SAEC achieves significantly higher detection recall and precision for predefined artifact classes in a novel environment, while also supporting the introduction of new user-defined event classes during operation. Participants responded significantly faster to critical events with SAEC, with a larger observed difference during the large-team phase. Comprehension-level situation awareness was also significantly higher with SAEC, with no statistically significant difference in overall perceived workload. Together, these findings demonstrate the potential of integrating language-guided event detection, semantic event characterisation, and event-dependent communication to support effective multi-robot supervision.
\end{abstract}


\maketitle

\section{Introduction}  \label{section:intro}
Supervising multiple autonomous robots in complex, unstructured environments places substantial cognitive demands on human operators \cite{Chung2022}. Supervisors must monitor spatially distributed agents, interpret and integrate diverse and potentially conflicting information from multiple sources, and allocate attention effectively under time pressure and uncertainty \cite{KarenPetersen2014}. A key responsibility of supervisors is noticing and responding to mission-relevant events, such as the detection of target objects, hazards, or changes in robot status. Event detection broadly refers to identifying salient occurrences within continuous data streams that warrant attention or action \cite{Hinze2009, Hu2022, Afyouni2022}. As robot teams scale and operate in increasingly dynamic settings, maintaining awareness of these events and determining which ones require immediate attention becomes progressively more challenging. These challenges are particularly acute in time-critical search-and-rescue and exploration scenarios, where environments are unfamiliar, events are heterogeneous, and task priorities can change rapidly \cite{Murphy2004}. Situation awareness (SA), commonly defined as the perception, comprehension, and projection of elements within the environment \cite{Endsley1995TowardSystems}, is therefore critical for effective supervision. In such settings, delays and losses of SA can cause supervisors to overlook important events, misallocate attention, or respond too slowly to time-critical situations, reducing both mission effectiveness and safety \cite{Schurr2007, Senaratne2025}. \smallskip

A growing body of work has explored automated perception and alerting to support supervisors of multi-robot systems in responding to events. Recent work has demonstrated effective detection of mission-relevant objects and hazards \cite{Tranzatto2022,Agha2021,Al-Hussaini2024}, while multimodal interfaces have demonstrated benefits for communicating information and supporting situation awareness \cite{Hong2017, Attfield2024}. However, many existing supervisory systems rely on predefined event classes and communication strategies that offer limited flexibility when mission objectives or supervisory information requirements change. Detectors are typically trained on narrowly specified object classes \cite{Kottege2024, Terry2020}, limiting their applicability in novel environments, while alert systems often employ uniform communication regardless of event relevance or supervisory load \cite{Al-Hussaini2024, Ohradzansky2021}. Furthermore, event detection and communication are typically developed and evaluated independently, with relatively little consideration of how adaptations introduced at the level of event definition should influence downstream event interpretation and communication. As a result, supervisory interfaces may struggle to adapt coherently as mission objectives, environmental conditions, and operator priorities evolve, making it more difficult for operators to prioritise time-critical information under increased workload and increasing the risk of overload from low-importance notifications \cite{Chung2022, Senaratne2025}. \smallskip

\begin{figure*}[!t]
    \centering
    \includegraphics[width=\textwidth]{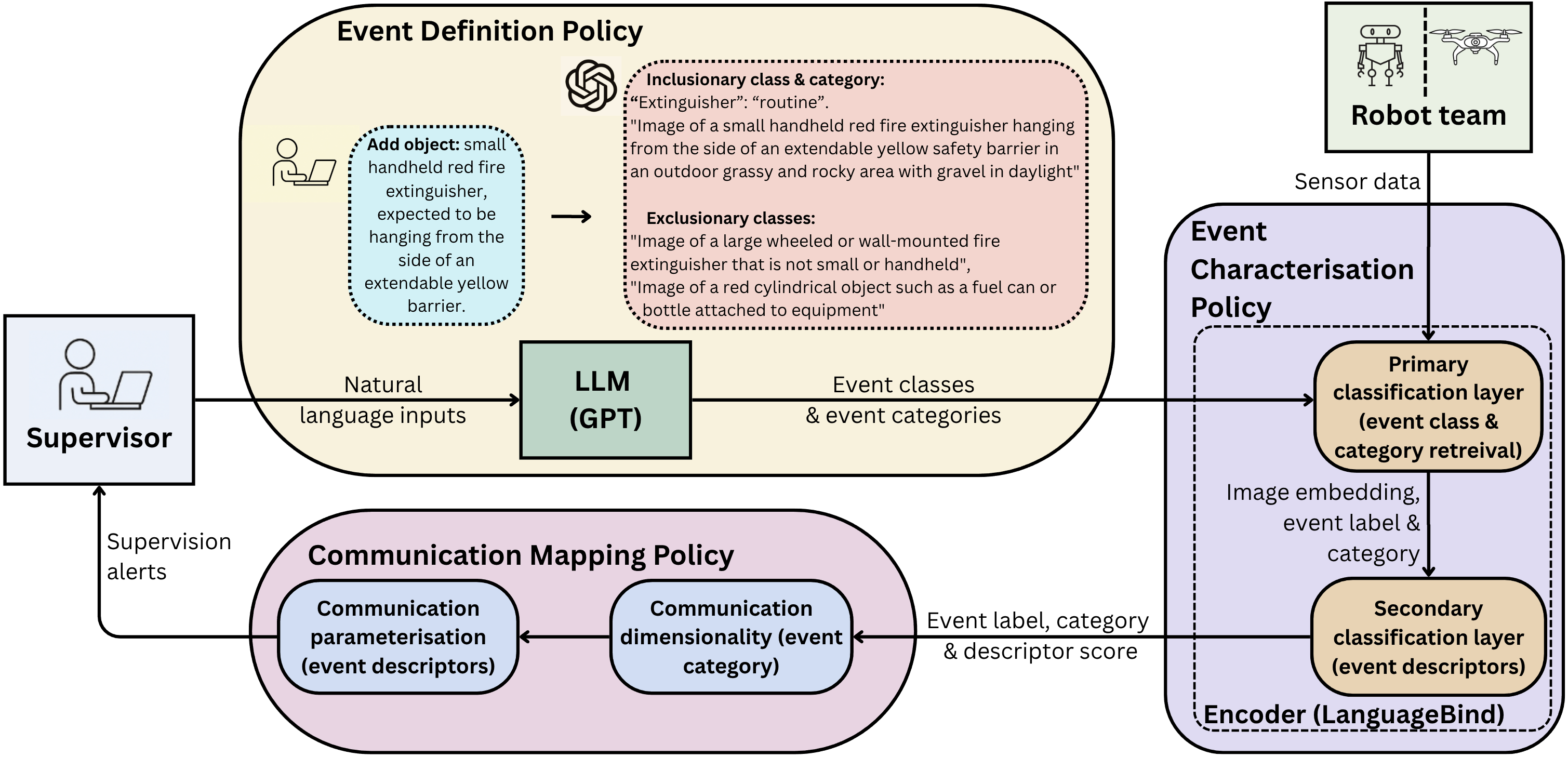}
    \caption{Overview of the proposed SAEC framework, consisting of three interconnected policies: the Event Definition Policy, which enables supervisors to define and refine events; the Event Characterisation Policy, which assigns semantic categories and descriptors; and the Communication Mapping Policy, which maps characterised events to communication strategies. Together, these policies enable adaptive system behaviour by propagating changes from event definition through characterisation to communication.}
    \label{fig:pipeline}
\end{figure*}

In this work, we propose the Semantic Adaptive Event-to-Communication (SAEC) framework, which links event definition, semantic event characterisation, and communication within a unified supervision pipeline. Language-guided event detection using a multimodal encoder and inclusionary and exclusionary descriptions has previously been investigated for multi-robot supervision~\cite{Attfield2026}. The proposed framework integrates this detection approach with human-adaptive event definition, semantic event characterisation, and event-dependent communication. The goal is not only to detect events, but to allow supervisors to adapt what constitutes a relevant event, understand the significance of detected events, and respond to events effectively under varying levels of workload. The key idea is that adaptations introduced at the level of event definition should be propagated through downstream event interpretation and communication, allowing supervisors to influence not only what is detected, but also how detected events are prioritised and presented. Following policy-based approaches to human--robot coordination \cite{KarenPetersen2014, Johnson2008}, we use the term \textit{policy} to refer to a well-specified regulatory mechanism governing system behaviour. The framework is structured around three interconnected policies: The \textit{Event Definition Policy} enables human-adaptive event definition through natural-language descriptions. The \textit{Event Characterisation Policy} augments detected events with semantic characterisations that capture task-relevant properties beyond categorical labels. The \textit{Communication Mapping Policy} maps these semantic representations to communication strategies designed to support prioritisation under varying supervisory demands. To realise this framework, a large language model (LLM) is employed to interpret and expand user inputs using task- and environment-specific context to generate structured textual event descriptions. These descriptions are then compared to visual observations using a multimodal encoder, enabling open-vocabulary, zero-shot detection of user-defined event classes without retraining. This allows detection behaviour to adapt as mission goals evolve and new environmental features become relevant. Figure~\ref{fig:pipeline} provides an overview of the proposed SAEC framework and illustrates how the three policies enable adaptive system behaviour. \smallskip

We evaluate the proposed approach in a real-world multi-robot user study inspired by search-and-rescue supervision. The study compares the proposed SAEC framework against a static baseline detector with fixed event definitions and non-adaptive alerting, examining detection performance, overall task performance, user response behaviour, situation awareness, and subjective workload across different team sizes. The results demonstrate that the SAEC framework improves detection performance in a novel environment, supports user-driven adaptation of event definitions, enables faster responses to critical events, with a larger observed advantage during the large-team phase, and enhances comprehension-level situation awareness, with no statistically significant difference in perceived workload.\smallskip

The main contributions of this paper are:
\begin{itemize}
    \item A policy-based adaptive supervision framework that links event definition (e.g. natural-language event descriptions), semantic event characterisation (e.g. categories and descriptors), and event-dependent communication within a unified event-to-communication pipeline.
    \item A human-adaptive event definition mechanism that enables supervisors to introduce and refine event classes during operation using natural-language input.
    \item A semantic event characterisation and communication approach that uses class-level categories to prioritise critical events through audiovisual alerts and instance-level descriptors to provide additional visual highlighting.
    \item A real-world multi-robot user study demonstrating improvements in detection recall and precision, critical-event response times, and comprehension-level situation awareness relative to a static baseline.
\end{itemize}

\section{Related Work} \label{section:background}
\textbf{Event Detection in Human--Robot Supervision:} In robotics and human--robot interaction (HRI), event detection has traditionally focused on narrowly defined triggers such as collisions, faults, or anomalies in robot behaviour \cite{Franzel2021, ChirayilNandakumar2024, Willibald2025}. In supervisory control and multi-robot systems, event-based abstractions have been used to reduce operator workload by filtering continuous sensor streams into discrete notifications \cite{KarenPetersen2014}. Rule-based and complex event processing frameworks have enabled the composition of temporal and logical relationships between events \cite{Branding1994, Alferes2006, An2020}. While effective in constrained settings, such approaches rely on fixed event definitions and handcrafted rules, limiting their ability to adapt to novel environments, evolving mission objectives, or user-specific priorities. This rigidity presents a challenge for real-world multi-robot supervision, where operators may need to adjust system behaviour in response to changing mission objectives and environmental conditions during deployment \cite{Jo2024}, requiring event definitions to be refined or extended without redesigning the underlying system. \smallskip

\textbf{Open-Vocabulary and Human-Adaptive Perception:} Adaptability remains a central challenge in robot perception. Supervised learning--based detectors can achieve strong performance when trained on large, task-specific datasets \cite{Terry2020}, but their reliance on fixed class definitions restricts generalisation to new contexts. Human-in-the-loop approaches have sought to address this limitation by allowing users to provide feedback, adjust parameters, or relabel data during operation \cite{Amershi2014, Holzinger2016}. In robotics, such approaches have supported interactive learning and online refinement, though often at the cost of increased user burden or retraining overhead. Previous work has explored semantic-level adaptation, allowing users to influence system behaviour through natural-language input rather than low-level parameter tuning \cite{Cakmak2012}. \smallskip

Recent advances in large language models (LLMs) have created new opportunities for open-vocabulary event detection. Previous work has explored LLM-based semantic anomaly detection by converting robotic observations into textual representations for contextual reasoning \cite{Elhafsi2023}. Although this enables flexible interpretation of complex situations, reliance on intermediate textual representations can result in information loss, while LLM-based reasoning may introduce latency that presents challenges for time-sensitive robotic applications \cite{Elhafsi2023, Sinha2024}. \smallskip

Multimodal foundation models offer an alternative to these text-mediated approaches by embedding visual, auditory, and linguistic inputs into shared representational spaces. Multimodal contrastive encoders enable direct comparison between sensor observations and natural-language descriptions without explicit transcription \cite{Girdhar2023, Zhu2023}, opening new opportunities for open-vocabulary and zero-shot perception. More recent open-vocabulary detectors, including Grounding DINO~\cite{Liu2024GroundingDINO} and YOLOE~\cite{Wang2025YOLOE}, have further demonstrated the ability to identify objects specified through natural-language prompts without retraining for each target class. More broadly, LLMs have increasingly been used as semantic interfaces for multi-robot systems, supporting natural-language task specification, task allocation, replanning, coordination, and human--robot interaction \cite{Li2026}. For example, CoMuRoS integrates task-aware event detection and interpretation with event-driven replanning in heterogeneous robot teams, allowing relevant events to be identified without requiring a fixed set of predefined event categories \cite{Borate2025}. While such approaches demonstrate how flexible event interpretation can support adaptive robot behaviour, comparatively little attention has been given to enabling human supervisors to modify event definitions during operation and linking these adaptations to supervisory alerts.\smallskip

\textbf{Semantic Event Tagging and Prioritisation:} Allowing supervisors to adapt event definitions raises a complementary challenge: how should detected events be represented once they have been identified? Prior work has recognised that effective operator support requires more than detecting isolated events, and has emphasised the importance of tagging and classifying events according to semantic attributes, such as criticality, urgency, or contextual relationships, to support filtering, prioritisation, and differentiated interface presentation \cite{KarenPetersen2014}. Such tagging enables interfaces to highlight important messages, suppress low-priority information, and reduce the risk of critical events being lost amid routine status updates. This design principle aligns with cognitive models of attention allocation, which characterise how attention is distributed based on factors such as salience, expectancy, effort, and value \cite{Wickens2008}. More recently, Ruan et al.~\cite{Ruan2025Framework} proposed a semantics-based situation-awareness framework that combines environmental indicators, including risk and signs of human activity, to characterise the operational significance of perceived information. Their approach highlights the value of semantic interpretation beyond individual detections, using aggregated environmental indicators to identify situations that may require additional reasoning or operator attention.\smallskip

In search-and-rescue and disaster-response domains, prioritisation is particularly critical. Human supervisors are required to monitor large volumes of heterogeneous sensor data under time pressure while identifying events that have immediate implications for victim safety, robot survivability, or mission success \cite{Murphy2004, Kleiner2007}. Operators must continuously interpret incoming information to assess not only whether an event has occurred, but also its relevance, urgency, and relationship to other observations in the environment \cite{Doroodgar2010}. As a result, semantic characterisation of events, beyond simple detection, plays an important role in supporting comprehension and decision-making during multi-robot supervision. Tagging events with semantic attributes that capture relevance, urgency, criticality, and contextual relationships provides a mechanism for structuring event streams in ways that better align with supervisory goals, and forms a basis for prioritised communication strategies under high cognitive load.\smallskip

\textbf{Event Communication and Situation Awareness:} Detecting events alone is insufficient to support effective human supervision; how detected events are communicated plays a critical role in operator performance and situation awareness (SA). SA is commonly conceptualised as the perception, comprehension, and projection of important elements in the environment \cite{Endsley1995TowardSystems}. In multi-robot supervision, maintaining SA becomes increasingly difficult as team size and event rates increase, often leading to attentional overload and degraded performance \cite{Schurr2007, Chen2011}. Recent work in multi-UAV supervision has also shown that environmental complexity, event clustering, and interface design affect operator situation awareness \cite{Jia2026MultiUAV}. A substantial body of work has explored the use of multimodal and nonverbal communication to support monitoring and vigilance tasks. Sensory and abstract cues can be effective for maintaining awareness \cite{Gunn2005}, and supplementing visual displays with auditory cues has been shown to reduce visual channel overload in multi-agent supervision \cite{Dixon2005, Wong2017}. \smallskip

Despite the potential benefits of multimodal cues, increasing the dimensionality of communication does not uniformly improve performance. Prior studies have shown that multimodal alerts are most beneficial for high-urgency events, while simpler or unimodal cues may be preferable for low-urgency situations \cite{Attfield2024, Bazilinskyy2018, Geitner2019}. Overly rich or frequent alerts can also increase mental workload and subjective effort \cite{Abich2017}. Together, these findings suggest that effective communication depends not only on the modality of alerts, but on when, why, and how information is presented. This has motivated adaptive communication strategies that vary interaction style based on task demands, urgency, and targeted levels of SA \cite{KarenPetersen2014, Avetisyan2022}. Recent work has further explored how semantic information and adaptive notifications can support human--robot interaction. Ruan et al.~\cite{Ruan2025HRI} evaluated the presentation of high-level environmental semantic indicators in a disaster-response task, reporting benefits for operator workload, trust, and responses when changing levels of autonomy. Jiang et al.~\cite{Jiang2026Help} investigated learning when robots should request human intervention, demonstrating the potential of context-sensitive alert generation to support effective human--robot teaming.\smallskip

Together, these studies demonstrate the value of adapting information presentation and supervisory interruptions to operational context. However, comparatively little attention has been given to how user-driven modifications to event definitions should influence downstream event characterisation and communication, or to evaluating the supervisory benefits of integrating these capabilities.\smallskip

\textbf{Motivation from the DARPA Subterranean Challenge:} The DARPA Subterranean (SubT) Challenge provides a concrete illustration of the challenges associated with detecting, validating, and responding to mission-relevant information in real-world multi-robot operations \cite{Chung2022}. During the challenge, teams were tasked with autonomously exploring complex underground environments and reporting diverse artifacts, including survivors, backpacks, and fire extinguishers \cite{DARPA2021}. Although many teams achieved extensive coverage and mapping, artifact reporting remained a major bottleneck. Human supervisors were required to validate detections under severe time pressure and uncertainty while monitoring multiple robots and information streams simultaneously \cite{Otsu2020, Kottege2024, Chung2022}. Even top-performing teams achieved confirmed artifact reporting rates substantially below the number of artifacts encountered, highlighting challenges in perception accuracy, event prioritisation, and human validation \cite{Chung2022}.\smallskip

Most SubT teams relied on supervised learning--based detectors trained on large, manually curated datasets \cite{Agha2021, Terry2020, Ohradzansky2021, Tranzatto2022}. While these systems achieved strong performance within the challenge domain, they required substantial engineering effort and relied on predefined artifact classes and task-specific training data. Although appropriate for the fixed objectives of the competition, this dependence on design-time event definitions can limit flexibility in deployments where mission priorities or objects of interest evolve over time. These experiences highlight the need for supervision frameworks that support adaptable perception, effective interpretation and prioritisation of detected events, and communication strategies that help supervisors allocate attention under real-world operational constraints.\smallskip

\textbf{Summary:} 
Prior work has demonstrated the value of automated event detection, open-vocabulary perception, semantic event interpretation, and adaptive communication for supporting human supervision of robotic systems \cite{KarenPetersen2014, Li2026, Avetisyan2022}. Recent approaches have increasingly integrated these capabilities, including task-aware event interpretation for multi-robot replanning \cite{Borate2025} and semantic information presentation to support human--robot interaction \cite{Ruan2025HRI}. However, comparatively little attention has been given to supervisory frameworks in which users can modify event definitions during operation and propagate these changes through semantic event characterisation to differentiated communication. In particular, the implications of such integration for detection performance, human response behaviour, and situation awareness remain underexplored. This motivates a unified adaptive pipeline connecting human-driven event definition, semantic interpretation, and event-dependent supervisory communication.

\section{Proposed Approach}

We propose the \textit{Semantic Adaptive Event-to-Communication} (SAEC) framework, a human-adaptive supervision framework that couples event definition, semantic event interpretation, and communication within a unified event-to-communication pipeline. The objective of the framework is to support supervisors in defining what constitutes an event, understanding the relevance of detected events, and responding appropriately under varying levels of supervisory workload.  The proposed framework consists of three interacting policies that regulate successive stages of the event-to-communication pipeline:

\begin{itemize}
\item \textbf{\textit{Event Definition Policy}}, which governs how events of interest are specified and refined.
\item \textbf{\textit{Event Characterisation Policy}}, which governs how detected events are interpreted and prioritised.
\item \textbf{\textit{Communication Mapping Policy}}, which governs how event information is communicated to the supervisor.
\end{itemize}

An overview of the framework is shown in Figure~\ref{fig:pipeline}. Adaptations to event definitions introduced through direct user input propagate through the downstream policies, influencing event prioritisation and communication without requiring further user intervention.\smallskip

\subsection{Event Definition Policy} 

Traditional event detection systems typically rely on predefined object classes and fixed detector configurations established during system design. In contrast, this policy treats event definition as a supervisory control mechanism, allowing supervisors to dynamically shape detection behaviour during deployment. At mission start, a short natural-language mission context describing the operational environment and task objectives is provided. This description serves as a mission-level semantic context for subsequent adaptation, enabling the LLM to interpret user-defined event descriptions relative to the mission and assign class-level semantic categories. Supervisors then specify events of interest using natural-language descriptions. These descriptions are processed by an LLM, which converts them into structured event representations suitable for language-guided event detection. In addition to generating descriptions of the target event, the LLM also generates exclusionary descriptions intended to reduce anticipated false positives by predicting visually or semantically similar objects or events in the environment. The generated inclusionary and exclusionary descriptions are displayed to the supervisor, who can subsequently refine them through further natural-language input. The policy allows supervisors to introduce new event classes or refine existing ones during operation without retraining the underlying detection model. Each event definition is associated with a class label; when a new definition is assigned an existing label, it replaces the previous definition for that class. Consequently, event definitions can evolve in response to changing mission objectives, unforeseen environmental conditions, or operator preferences. To support runtime adaptation, supervisors interact with an Event Definition Interface that allows new event descriptions to be entered using free-form natural language with minimal interaction overhead.\smallskip

Event detection uses the language-guided approach described in \cite{Attfield2026}, which compares robot observations with inclusionary descriptions of target events and exclusionary descriptions of potential confounds using a multimodal contrastive encoder. The SAEC framework incorporates this detection approach into an interactive supervisory pipeline, enabling event definitions to be updated during operation and linking detected events to semantic characterisation and event-dependent communication. Whereas \cite{Attfield2026} evaluated language-guided event detection and the generation of inclusionary and exclusionary descriptions, the present work evaluates their integration with participant-driven event adaptation, semantic characterisation, and differentiated communication in an end-to-end multi-robot supervision study. As illustrated in Figure~\ref{fig:pipeline}, the multimodal encoder (LanguageBind~\cite{Zhu2023}) embeds incoming robot images and event descriptions into a shared representational space. For each image, similarity scores are normalised using a softmax over the shared set of inclusionary and exclusionary classes, and detections are generated when an inclusionary score exceeds a confidence threshold. Exclusionary classes can therefore suppress false positives by reducing the relative scores assigned to inclusionary classes. Because normalisation is performed over the shared set of classes, introducing new inclusionary or exclusionary descriptions also changes the normalised scores assigned to existing classes, even when their underlying image--text similarities remain unchanged. To prevent repeated notifications of the same object, detections are further filtered using spatial duplicate suppression based on robot pose. If the same robot detects the same event class again without moving beyond a predefined distance threshold (1 m in this study), the repeated detection is suppressed and no additional event is communicated.\smallskip

\subsection{Event Characterisation Policy} 

This policy augments detected events with semantic information to support comprehension and prioritisation. This characterisation operates at two levels: (1) class-level categories, which describe the anticipated relevance of an event class to the mission; and (2) instance-level descriptors, which describe properties of individual event occurrences. Class-level characterisation assigns semantic categories to event classes at creation time. These categories describe the anticipated relevance of an event class to the mission. If not explicitly specified by the supervisor, categories are assigned automatically by the LLM using the mission description as context and a set of criticality keywords, e.g. "danger", "victim". In the present implementation, two class-level categories were used: \textbf{Critical} (events directly related to the primary supervisory objectives) and \textbf{Routine} (all remaining events).\smallskip

Instance-level characterisation assigns descriptors to individual event occurrences. Unlike class-level categories, these descriptors may vary between detections of the same event class and capture properties relevant to prioritisation and aggregation, independent of event identity. The proposed framework reuses the image embeddings generated during event detection and compares them with the language embeddings of the descriptor prompts. To evaluate descriptor-based event characterisation, we consider a single instance-level descriptor: \textbf{multiplicity}. Multiplicity indicates whether a detection corresponds to a single instance or multiple instances of the detected event class within an image frame. This descriptor was selected because it can be naturally expressed in language and is relevant to search-and-rescue supervision, where scenes containing multiple objects of interest may warrant increased attention. This choice also aligns with prior work on event-based supervision, which emphasises that aggregation of multiple simultaneous or repeated detections into higher-level events can support filtering and prioritisation in multi-robot interfaces \cite{KarenPetersen2014}. For multiplicity, descriptor prompts are conditioned on the detected label (e.g., ``one survivor'' versus ``multiple survivors''). While only multiplicity is evaluated in this study, the proposed framework is agnostic to the specific descriptor set and can support additional task-specific descriptors.\smallskip

\subsection{Communication Mapping Policy} 

This policy governs how semantically characterised events are communicated to the supervisor. The input to this policy is a structured event representation consisting of:

\begin{itemize}
\item the event label,
\item class-level semantic categories, and
\item instance-level descriptor values.
\end{itemize}

The output is a communication strategy specifying the modality and parameters of the resulting notification. The design of this mapping is motivated by prior findings that multimodal communication is particularly beneficial for conveying cognitively demanding or high-priority information under increased supervisory load \cite{Attfield2024}. Accordingly, events characterised as \emph{critical} are communicated using audiovisual notifications, while \emph{routine} events are communicated using visual-only notifications. Descriptor information is expressed through communication parameters that modify alert characteristics. In the present implementation, multiplicity is conveyed through increased visual highlighting and audio pulse frequency. Although the mappings used in this study are fixed, the policy structure permits future adaptation of communication strategies according to user preferences, operational context, or task requirements.\smallskip

\subsection{Operational Flow} 

At runtime, images collected by the robot team are processed through the event-to-communication pipeline. User adaptations introduced through the Event Definition Policy modify the event definitions available to the detector. Detected events are subsequently characterised by the Event Characterisation Policy and then mapped to communication strategies by the Communication Mapping Policy. Consequently, changes introduced at the event-definition level propagate through the downstream stages of the framework, allowing event prioritisation and communication behaviour to adapt without requiring retraining or reconfiguration of the underlying perception system. Algorithm~\ref{alg:adaptive_pipeline} summarises the runtime execution of the proposed framework.\smallskip

\begin{algorithm}[!htbp]
\setlength{\algomargin}{0pt}
\IncMargin{0em}
\SetAlgoNoLine
\DontPrintSemicolon

\KwIn{Mission context $D$; initial inclusionary classes $\mathcal{I}$, categories $C$, and exclusionary classes $\mathcal{E}$; user input $U$ (optional); RGB image $I_t$; event-detection threshold $\tau_e$; multiplicity threshold $\tau_m$}

\KwOut{Event notification: label $L$, modality $M$, multiplicity highlighting $H$}

\BlankLine
\textbf{Initialisation:}\\
Receive mission context $D$ and initial event definitions $(\mathcal{I},\mathcal{E},C)$\;

\BlankLine
\textbf{Event Definition Policy}\\
\If{user provides new description $U$}{
  Use LLM with mission context $D$ to generate inclusionary class $I_{\text{new}}$, exclusionary set $E_{\text{new}}$, and category $C_{\text{new}}\in\{\text{critical},\text{routine}\}$ if not specified by the supervisor\;
  Add the new event definition, or replace the existing definition and associated exclusions if its label already exists\;
  Set $C(I_{\text{new}})\leftarrow C_{\text{new}}$\;
}

\BlankLine
\ForEach{incoming image frame $I_t$}{

  \BlankLine
  \textbf{Event detection}\\
  Compute image embedding $v_t$\;
  Compute similarity scores $s(x)$ for all $x\in\mathcal{I}\cup\mathcal{E}$ and apply softmax\;

  \BlankLine
  \textbf{Event triggering and duplicate suppression}\\
  \If{any inclusionary class $I_i\in\mathcal{I}$ has score $s(I_i)>\tau_e$}{
    Assign event label $L\leftarrow I_i$ and retrieve category $C(L)$\;
    Suppress detection if the same robot last detected class $L$ within $1\,\mathrm{m}$ of its current pose\;

    \If{detection is not suppressed}{
      \textbf{Event Characterisation Policy}\\
      Reuse $v_t$ to compute multiplicity score $d_t$ from prompts conditioned on $L$\;

      \BlankLine
      \textbf{Communication Mapping Policy}\\
      Assign $M\leftarrow$ audiovisual if $C(L)$ is critical, else visual-only\;
      Assign multiplicity highlighting $H$ if $d_t>\tau_m$\;

      \BlankLine
      Notify supervisor with $(L,M,H)$\;
    }
  }
}
\caption{End-to-end adaptive event detection, semantic characterisation, and communication pipeline.}
\label{alg:adaptive_pipeline}
\end{algorithm}

\section{User Study}
\label{section:user_study}

To evaluate the proposed SAEC framework in a realistic supervisory context, we conducted a user study involving the supervision of a multi-robot search-and-rescue mission. The study examined how the adaptive system, with event definition, characterisation, and communication policies, influence supervisor performance, situation awareness, and workload compared to a static baseline system.

\subsection{Hypotheses}

The user study was designed to evaluate the impact of the proposed SAEC framework on event detection and supervisory performance relative to a static baseline. Specifically, we examined detection accuracy, response prioritisation, and cognitive outcomes under varying levels of supervisory load. We hypothesised that:

\begin{enumerate}
\item[\textbf{H1}] \textbf{(Detection Performance):} The SAEC framework achieves higher event-detection recall and precision than the static baseline when detecting predefined artifact classes in a novel environment.
\item[\textbf{H2}] \textbf{(Event Prioritisation):} The SAEC framework enables faster supervisor responses to critical events than the static baseline, particularly under higher supervisory load.
\item[\textbf{H3}] \textbf{(Situation Awareness):} The SAEC framework improves supervisor situation awareness, as measured by SAGAT, relative to the static baseline.
\end{enumerate}

\subsection{Mission Scenario}

\begin{figure}
    \centering
    \includegraphics[width=1\linewidth]{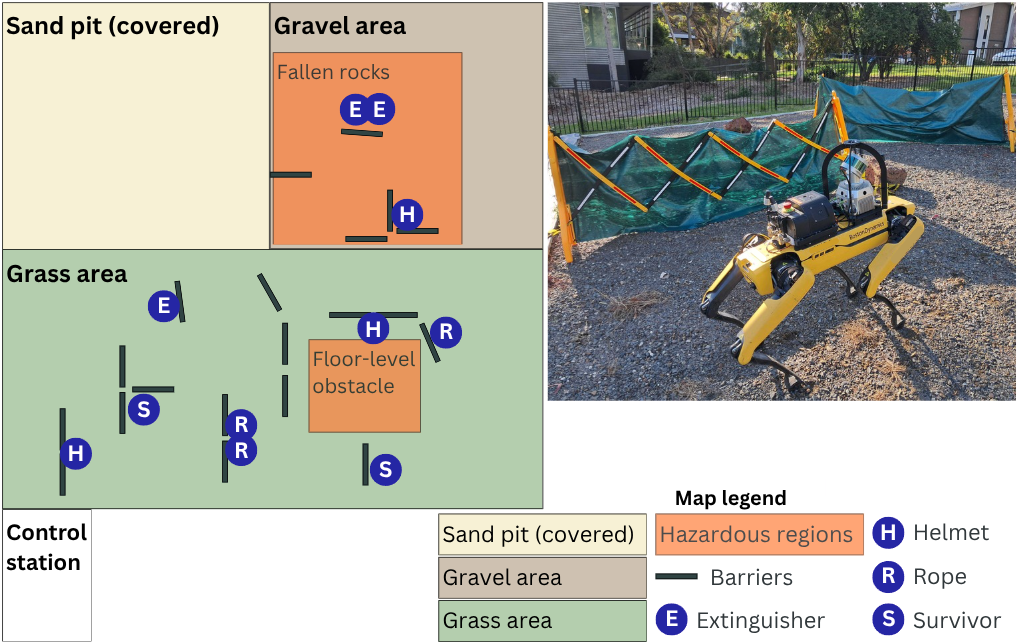}
    \caption{Experimental environment used in the user study. \emph{Left:} Schematic representation of the search-and-rescue scenario (not shown to participants), showing terrain regions (sand pit, gravel, and grass), barriers, hazardous regions (fallen rocks and floor-level obstacle), the robot starting position, control station from where the user supervises the robots, and a representative object layout. \emph{Right:} Spot robot operating within the physical environment during the study. The scenario covered an area of approximately $15\,\mathrm{m} \times 15\,\mathrm{m}$.}
    \label{fig:spot_pic}
\end{figure}

Participants supervised a search-and-rescue mission inspired by the DARPA Subterranean Challenge \cite{Chung2022}. Robots explored a maze-like environment while participants monitored robot status, assigned navigation tasks, and confirmed detected events. Each run lasted approximately six minutes and took place in a $15\mathrm{m} \times 15\mathrm{m}$ environment containing grass, gravel, and tarp-covered sand terrain. Robot movement was constrained by a maze constructed from extendable barriers. Figure~\ref{fig:spot_pic} shows the Boston Dynamics Spot quadruped robot used in the study and a schematic of the study environment.\smallskip

\begin{figure}
    \centering
    \includegraphics[width=1\linewidth]{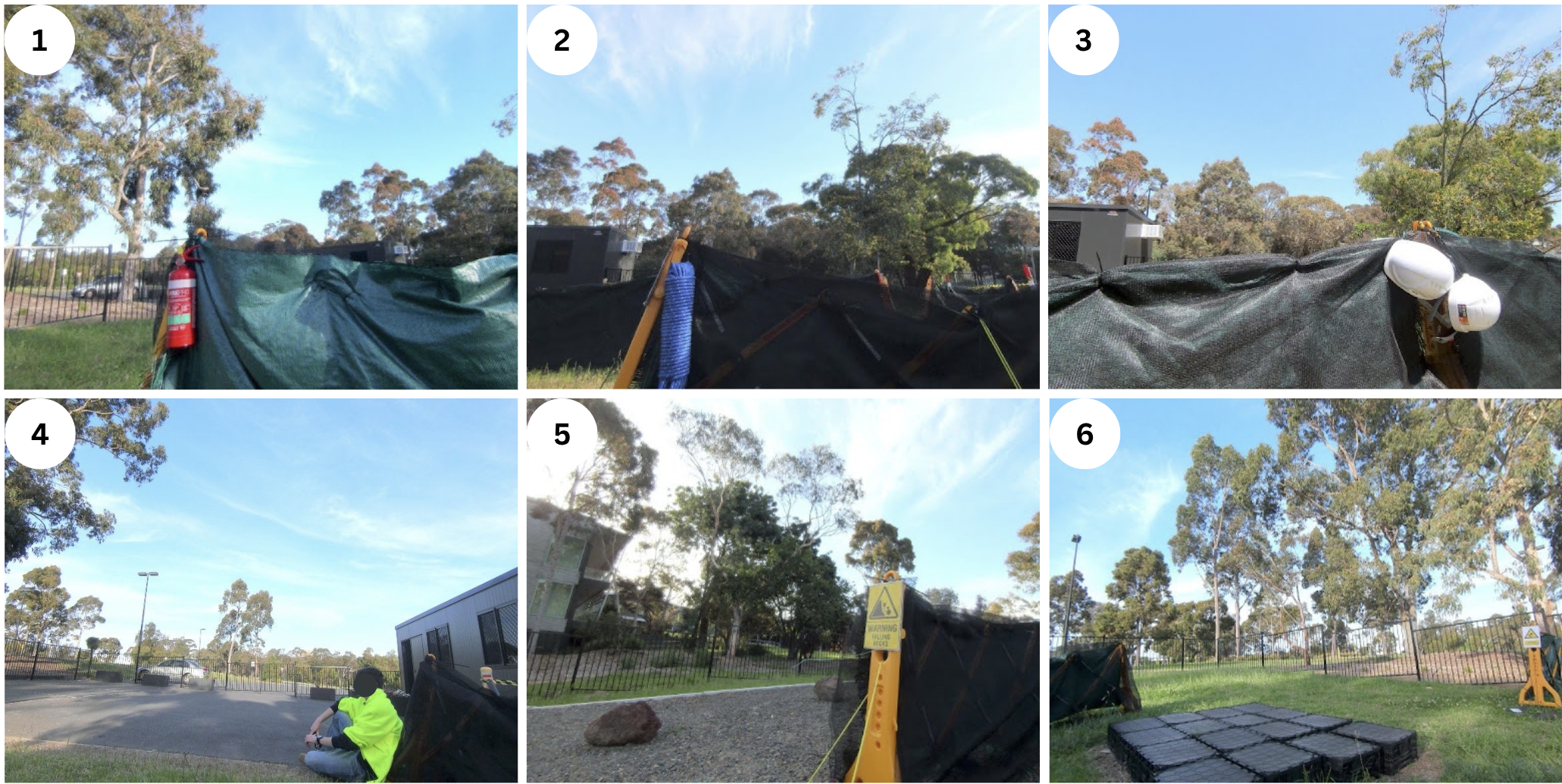}
    \caption{Artifacts used during the user study: (1) fire extinguisher, (2) rope, (3) helmet, (4) survivor, (5) "Falling rocks" hazardous area sign, and (6) "Ground level obstacles" hazardous area, with boxes creating the obstacle for the robot to climb over and a warning sign in the background. The helmet image (3) also represents a sample artifact pair.}
    \label{fig:artifacts_pic}
\end{figure}

Artifacts included one critical class (human survivors) and three routine classes (fire extinguishers, helmets, and ropes). In addition, participants were instructed to monitor for hazard signs that indicated dangerous regions of the terrain. Two hazardous regions were marked using multiple colocated warning signs to emphasise area-level risk. While most artifacts were positioned individually, a small number were intentionally arranged as pairs to enable evaluation of descriptor-based event characterisation through object multiplicity. Figure~\ref{fig:artifacts_pic} shows the artifacts used throughout the study.

The robot team consisted of one physically deployed Boston Dynamics Spot robot operating in real time, alongside up to three virtual robots represented through prerecorded ROS bag data collected during previous physical runs in the same environment. Camera feeds, mapping information, and robot-status updates from the virtual robots were replayed in real time and presented through the same supervisory interface as the live robot. The interface displayed the positions and mapping information of all robots on a shared map, making the live and virtual robots appear to operate concurrently within the same environment. However, participants could issue navigation commands only to the physical robot, by selecting from predefined waypoint sequences, while the virtual robots followed fixed recorded trajectories. This hybrid approach enabled participants to supervise multiple concurrent streams of real-world robot observations and event notifications without requiring the simultaneous deployment of four physical robots. \smallskip

Each mission began with a small-team phase consisting of one live robot and one virtual robot. Additional virtual robots were introduced midway through the mission, creating a large-team phase consisting of one live robot and three virtual robots. This increase in team size was intended to increase supervisory demands. The live robot followed predefined sequences of waypoints and entered an idle state upon completion of each sequence, requiring participants to send the next group of waypoints using the ``Send List'' button on the supervision interface. Participants therefore needed to maintain awareness of both detected events and robot status throughout the mission to maximise map coverage and locate artifacts efficiently.

\subsection{Experimental Design and Conditions}

The study employed a within-participants design with one experimental factor and one workload manipulation. The experimental factor was the event detection and communication framework, with participants completing one mission using the static baseline method and one mission using the proposed SAEC framework. Condition order was counterbalanced to mitigate learning effects. The workload manipulation consisted of the small-team phase followed by the large-team phase.

The mission context described a search-and-rescue scenario in which locating survivors and maintaining awareness of environmental hazards constituted the primary objectives, with other tasks and detections considered secondary. Participants completed missions under two conditions:

\begin{itemize}
\item \textbf{Static method.} A pre-trained YOLO-based object detector developed for the DARPA SubT Challenge. The detector used fixed object classes and uniform event presentation, providing no mechanism for event adaptation, semantic prioritisation, or adaptive communication. The detector was trained using approximately 40,000 manually annotated images \cite{Kottege2024}. The baseline detector was used with its original DARPA SubT configuration and detection thresholds, without retuning for the present study. Both systems applied spatial duplicate suppression before generating event notifications, although the baseline used estimated artifact locations, whereas SAEC used the detecting robot's location. The study used the same artifact classes targeted by the detector, but the specific physical instances used in the study were independently sourced and were not drawn from the original SubT deployment environment.

\item \textbf{SAEC framework.} The proposed language-guided adaptive event-to-communication framework. Detection of the mission artifacts was initialised using natural-language descriptions rather than task-specific retraining. Specifically, DARPA-provided textual descriptions of each artifact \cite{DARPA2021}, together with researcher-provided mission and environment descriptions, were processed using the Event Definition Policy to generate an initial set of inclusionary classes and five baseline exclusionary classes representing general environmental features and a ``not sure'' alternative. The Event Characterisation Policy additionally assigned class-level semantic categories using the same mission context. This initial set of event definitions and categories was identical for all participants and served as a common foundation that participants could further refine during operation using the Event Definition Interface. Further details of the initial class configuration and GPT prompting procedures are provided in the supplementary material.
\end{itemize}

The two conditions differed in the event detection and communication framework used. Two map configurations were used, differing in prescribed robot routes and artifact placements, with their assignment to the two experimental conditions counterbalanced across participants. The same physical test area, supervisory tasks, and experimental procedures were used in both conditions. Within each map configuration, prerecorded robot observations and prescribed routes were fixed, although the timing of the live robot's progression depended on when participants issued subsequent waypoint sequences.

\subsection{Supervisory Interfaces and Policy Instantiation}

\begin{figure*}[t]
    \centering
    \includegraphics[width=1\textwidth]{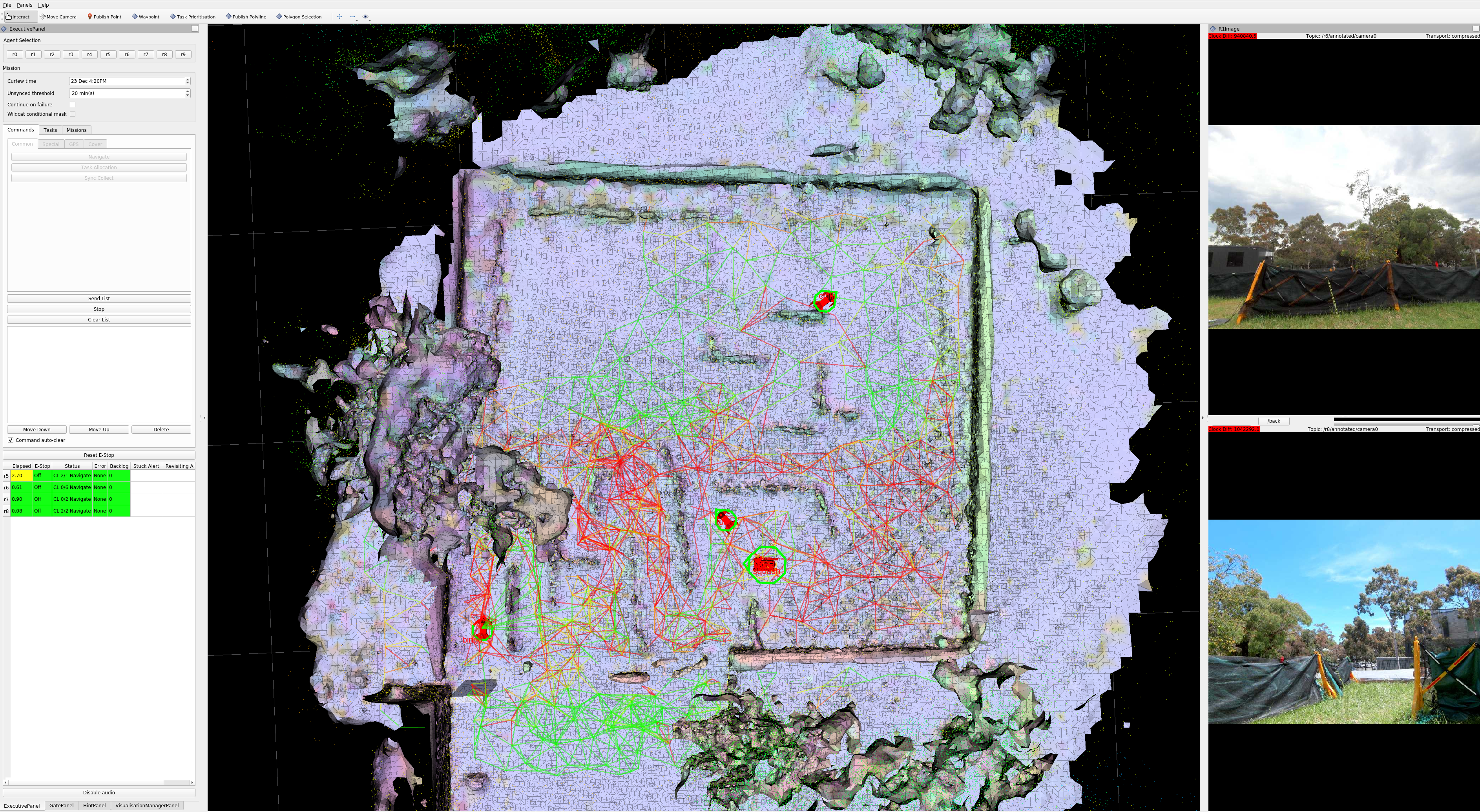}
    \caption{Supervisory interface used in the user study. On the left, the Executive Panel allows participants to send search commands to the real Spot by selecting "r5" and pressing "Send list". At the bottom of this panel, the active robots' statuses are shown. The centre of the interface shows the map of the testing area generated by the robots' SLAM, as well as the four robots' locations. On the right, two video panels allow participants to view front, side, and rear camera feeds from any active robot, with live footage from the physical robot and prerecorded footage from the virtual robots.}
    \label{fig:interface_pic}
\end{figure*}

Participants interacted with a primary supervision interface displaying robot positions, maps, status information, and camera feeds, and a secondary event-focused interface presenting detected events. Both interfaces were presented in separate windows on a single display, requiring participants to switch between them during supervision. Figure~\ref{fig:interface_pic} shows the supervision interface used throughout the study.\smallskip

Camera observations from the live robot and prerecorded robot streams were processed through the same event-detection pipeline within each experimental condition. In the SAEC condition, additions or refinements to event definitions were applied to all active robot streams, allowing supervisors to adapt detection behaviour across the entire team during operation. In both conditions, participants could approve or reject detections by comparing event labels with associated images. In the SAEC condition, the event interface additionally included the Event Definition Interface, allowing participants to introduce new event classes or refine existing ones using natural-language descriptions through the Event Definition Policy. The Event Characterisation Policy operated at two levels: class-level categories (critical or routine) were assigned when event definitions were created, while instance-level characterisation was instantiated using a single descriptor, \emph{multiplicity}. Multiplicity was inferred by comparing the image embedding generated during event detection against descriptor prompts conditioned on the detected event label (e.g., ``one survivor'' versus ``two or more survivors''), producing a multiplicity score for each detected event. \smallskip

The Communication Mapping Policy used both the event category and multiplicity score to determine event presentation. Consistent with previous findings that multimodal alerts improve communication of high-priority information in human-supervised multi-robot systems \cite{Attfield2024}, critical events were displayed in red and accompanied by an auditory beeping alert, whereas routine events were presented using visual-only cues. Auditory alerts continued while critical detections remained awaiting a response, even when the primary supervision interface was the active window. Events whose multiplicity score exceeded the threshold $\tau_m$ received additional visual emphasis within the event list through double-asterisk (**) highlighting. For critical events, the communication mapping also specified an increased auditory beep frequency when multiplicity was detected. However, as no paired critical events were included in the study, multiplicity highlighting was evaluated primarily through visual cues associated with routine events. Thus, event criticality determined the notification modality, while multiplicity provided additional emphasis through the available communication channels. In contrast, the static condition presented all detections uniformly, with no event adaptation, semantic prioritisation, descriptor annotations, or auditory alerts. The event-detection threshold ($\tau_e$) was fixed at 0.5, while the multiplicity threshold ($\tau_m$) was set to 0.9 following preliminary testing. Both thresholds were held constant throughout the user study. The event-detection threshold was chosen conservatively to limit the frequency of notifications presented to supervisors.

\subsection{Measures}

System and user performance were assessed using objective and subjective measures aligned with the three study hypotheses. Detection performance (H1) was evaluated using artifact-level recall and alert-level precision for the four predefined artifact classes (survivors, fire extinguishers, helmets, and ropes). Recall was calculated as the proportion of encountered artifacts correctly detected at least once. An artifact was considered encountered if it appeared in the corresponding robot's camera observations. Encounters in the prerecorded streams were established from the known recordings, while those in the live robot's stream were established through manual inspection of the recorded mission footage. Recall was aggregated across the robot team, with each detected artifact counted once regardless of repeated detections. Precision was calculated at the alert level as the proportion of generated notifications that correctly identified an artifact, with incorrect labels and spurious detections counted as false positives. These metrics were calculated after each system's duplicate-suppression procedure and independently of participant confirmation decisions. For each participant, recall and precision were calculated by aggregating the relevant counts across the four artifact classes before computing the respective metrics. These participant-level scores were then averaged across runs. Response prioritisation (H2) was assessed through participant response times to detected events across experimental conditions and team-size phases. Event response time was defined as the interval between a detection appearing in the event list and the participant confirming or rejecting it. Response-time measurements were paused during SAGAT quizzes, so time spent completing the quizzes did not contribute to the recorded response times.\smallskip

Situation awareness (H3) was measured using the Situation Awareness Global Assessment Technique (SAGAT)~\cite{Endsley1998}. Three quizzes were administered during each mission at approximately regular but unannounced intervals. During each quiz, the mission was paused and participants answered questions assessing perception (SA1), comprehension (SA2), and projection (SA3). Questions were repeated and rotated across quizzes, with each mission comprising five SA1 questions, eight SA2 questions, and three SA3 questions in total, consistent across experimental conditions. Correct answers were established retrospectively through manual inspection of the recorded ROS bag files and reconstruction of the mission state at the time of each quiz. Responses were scored as correct or incorrect, with scores aggregated separately for each SA level.\smallskip

Additional exploratory analyses examined the detection of participant-defined event classes, semantic descriptor accuracy, responses to robot operational status changes, and team task performance. Responses to robot operational status changes were measured as the interval between the real robot entering an idle state and the participant issuing the next waypoint sequence. Subjective workload was assessed after each mission using NASA--TLX questionnaires~\cite{Hart1988}, alongside participant preferences regarding the two conditions.\smallskip

\subsection{Participants}

The study was approved by the Monash University Human Research Ethics Committee (Project ID 50135), with reciprocal ethics endorsement and clearance granted by CSIRO (Reference 175/25). An \emph{a priori} power analysis for the planned paired comparison of SAGAT scores between conditions, based on published effect sizes~\cite{Hultin2019}, indicated a minimum sample size of 12 participants. To account for potential exclusions and provide additional observations for other study measures, 15 participants were recruited. Participants were recruited through poster advertisements, university community channels, and word of mouth. All participants provided informed consent prior to participation. The majority (10/15) were students or researchers affiliated with the university robotics laboratory, providing a technically informed participant pool appropriate for a multi-robot supervision task. Participants had a mean age of 29.1 years (SD = 4.1). They reported moderate experience with robotics (M = 3.3, SD = 1.1), lower experience supervising robots (M = 2.6, SD = 1.1), moderate familiarity with robot-monitoring interfaces (M = 2.8, SD = 1.1), and moderate familiarity with large language models and prompting (M = 3.3, SD = 1.0).

\subsection{Statistical Analysis}

Statistical comparisons between the SAEC and static baseline conditions were conducted using paired-samples $t$-tests for detection performance, team task performance, situation awareness, and subjective workload. Wilcoxon signed-rank tests were additionally conducted as non-parametric sensitivity analyses for detection recall and precision, and for the three SAGAT levels (SA1, SA2, and SA3). The SAGAT Wilcoxon comparisons were adjusted using the Holm--Bonferroni procedure across the three levels, separately from the corresponding paired $t$-test comparisons. Analyses of individual NASA--TLX subscales were considered exploratory.\smallskip

Event response times were analysed using paired-samples $t$-tests and linear mixed-effects models. For paired comparisons, event-level observations were aggregated to participant-level mean response times within each relevant condition, event category, and team-size phase. Paired comparisons examined differences between the SAEC and static baseline conditions for critical events, as well as differences between routine and critical events and between single- and multiple-object events within the SAEC condition. Linear mixed-effects models were fitted to untransformed response times, with event characteristics, team size, and their interaction included as fixed effects, and participant identity as a random intercept to account for repeated observations. Fixed-effect significance was assessed using Wald tests. To account for differences in the composition of critical events between conditions, an additional sensitivity analysis was restricted to survivor detections, which were present in both conditions. Participant-level mean response times were analysed using a two-way repeated-measures ANOVA with condition (static baseline versus SAEC) and team-size phase (small versus large) as within-participant factors. Phase-specific paired comparisons were adjusted using the Holm--Bonferroni procedure. As a non-parametric sensitivity analysis, participant-level condition-by-phase contrasts were additionally evaluated using a Wilcoxon signed-rank test.\smallskip

Holm--Bonferroni correction was applied within the following families of comparisons: critical-event response times between methods across the two team-size phases; survivor-only response times between methods across the two phases; routine versus critical response times within SAEC across the two phases; single- versus multiple-object response times within SAEC across the two phases; and comparisons across the three SAGAT levels (SA1, SA2, and SA3). Statistical significance was assessed at $\alpha=0.05$. Statistical analyses were performed in Python using SciPy and statsmodels.

\section{Results}
\label{sec:results}

We first compare detector performance between the SAEC framework and the static baseline, before examining user-driven event adaptation and semantic event characterisation. We then evaluate response prioritisation, team task performance, and cognitive outcomes. The analyses address the three study hypotheses alongside exploratory evaluations of the framework's adaptive and semantic capabilities.

\subsection{Detector Performance}

\begin{figure}
    \centering
    \includegraphics[width=1\linewidth]{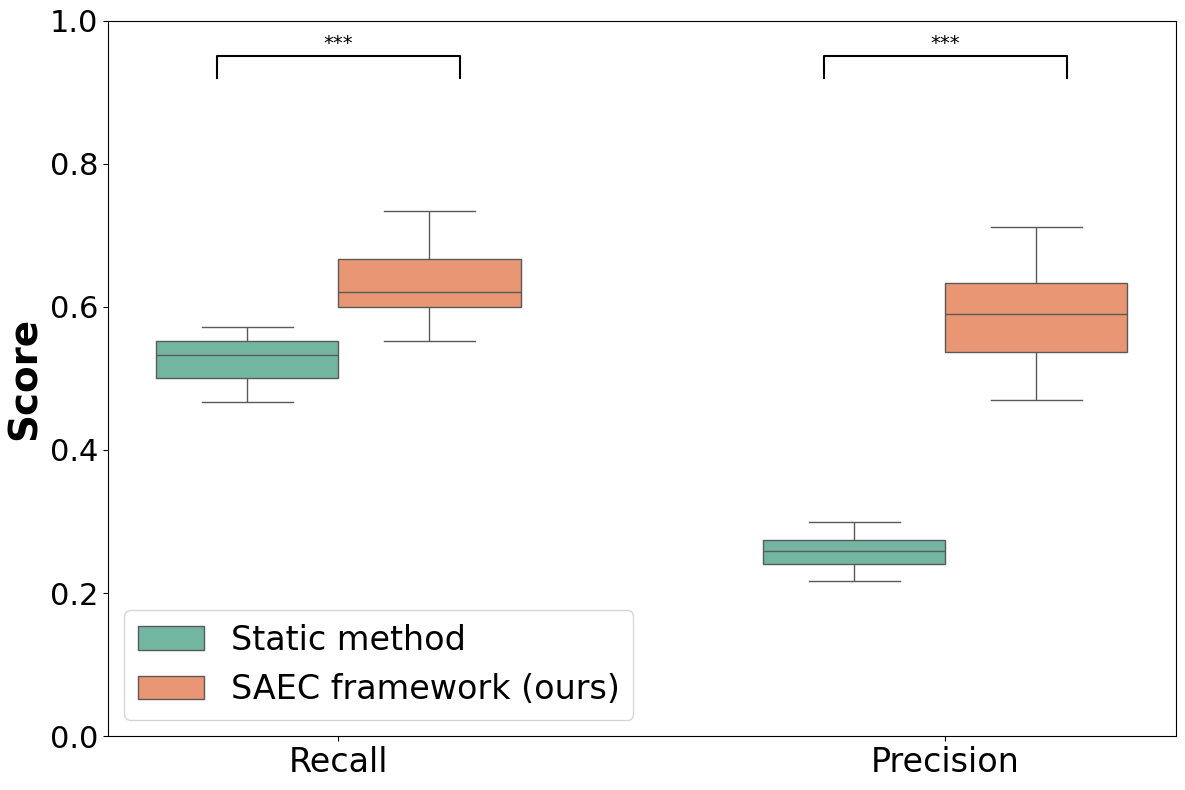}
    \caption{Team-level detection performance comparing the static baseline detector and the SAEC framework, measured using artifact-level recall and alert-level precision. Boxplots show the distributions of recall (left) and precision (right) across experimental runs ($N=15$), aggregated over the primary artifact classes (survivors, fire extinguishers, helmets, and ropes). Brackets indicate significant differences between conditions (*** $p<0.001$, paired $t$-tests).}
    \label{fig:classification}
\end{figure}

We first compared detection performance between the SAEC framework and the static baseline using artifact-level recall and alert-level precision for the primary artifact classes (survivors, fire extinguishers, helmets, and ropes). For each participant, true positives, false positives, and false negatives were aggregated across these classes before calculating recall and precision. The resulting participant-level scores were then averaged across runs. These metrics were computed independently of participant responses via manual inspection of detection images. Although prerecorded bag streams were identical across runs within each map configuration, detections differed between conditions. The static baseline produced fixed outputs from a fine-tuned YOLO detector, whereas the SAEC framework employed a language-guided detector whose behaviour could vary due to real-time inference, latency effects, and changes to the shared set of inclusionary and exclusionary classes introduced by participants. Averaged across runs, the SAEC framework achieved significantly higher recall and precision than the static baseline (Figure~\ref{fig:classification}). Mean recall increased from 0.52 ($SD = 0.03$) to 0.64 ($SD = 0.05$), while mean precision increased from 0.26 ($SD = 0.02$) to 0.59 ($SD = 0.07$). Paired $t$-tests confirmed that both improvements were statistically significant (recall: $t(14)=8.76$, $p<0.001$, $d_z=2.26$; precision: $t(14)=17.06$, $p<0.001$, $d_z=4.41$), with Wilcoxon signed-rank tests yielding the same conclusions ($p<0.001$ for both metrics).

\subsection{Event Detection Adaptation}

To examine the runtime adaptation capabilities of the Event Definition Policy, we evaluated the introduction and refinement of user-defined event classes during operation. In the study instructions, participants were advised that they would need to create a new event class for hazard signs using the Event Definition Interface in order to receive hazard alerts. Twelve of the fifteen participants did so after encountering a hazard sign during the study demo, creating the new class at the start of the mission. Across these participants, hazard-sign detections during the mission proper achieved high average precision ($M = 0.94$), suggesting that the automatically generated inclusionary and exclusionary descriptions provided effective discrimination for newly introduced event classes. Object-level recall was lower ($M = 0.27$) than for predefined artifact classes ($M = 0.64$), partly reflecting the effects of clustered hazard signs and pose-based duplicate suppression. Hazard signs were intentionally clustered within two hazardous regions, and pose-based duplicate suppression reduced repeated detections of colocated signs. When performance was evaluated at the level of hazardous regions, defined as whether at least one sign was detected within each region, average recall increased to 0.50. \smallskip

Table~\ref{tab:class_adaptation} further illustrates how user-driven refinement strategies influenced detection performance. Participants who provided more specific inclusionary descriptions, such as colour or location cues, achieved substantially higher recall while maintaining near-perfect precision (up to 46\% object-level recall and 89\% area-level recall). Five participants additionally introduced explicit exclusionary classes, and this subgroup exhibited slightly higher average precision. For example, one participant introduced an explicit exclusionary class referring to "bollards" after observing repeated false positives on red-and-white safety bollards that visually resembled fire extinguishers. For this participant, the number of false-positive extinguisher detections was approximately 20\% below the mean for the SAEC condition. While this single instance is not sufficient to draw quantitative conclusions, it provides a concrete example of how supervisors can leverage domain knowledge to correct systematic perceptual confusions through natural-language refinement.\smallskip

\begin{table}[t]
\centering
\caption{Effects of user-driven class adaptation strategies on hazard-sign detection performance and exclusionary class refinement. Results are reported descriptively due to small subgroup sizes.}
\label{tab:class_adaptation}
\scriptsize
\begin{tabularx}{\columnwidth}{Xcccc}
\toprule
\textbf{Adaptation strategy} & \textbf{Level} & \textbf{n} & \textbf{Recall} & \textbf{Precision} \\
\midrule
\multicolumn{5}{l}{\textit{Inclusionary class refinement (hazard signs)}} \\
All hazard classes & Object & 12 & 0.27 & 0.94 \\
\quad + Colour cue & Object & 3 & 0.41 & 1.00 \\
\quad + Location cue & Object & 3 & 0.46 & 1.00 \\
All hazard classes & Area & 12 & 0.50 & 0.94 \\
\quad + Colour cue & Area & 3 & 0.78 & 1.00 \\
\quad + Location cue & Area & 3 & 0.89 & 1.00 \\
\midrule
\multicolumn{5}{l}{\textit{Exclusionary class refinement (predefined artifact classes)}} \\
User-added exclusionary classes & Object & 5 & 0.66 & 0.61 \\
No user-added exclusionary classes & Object & 10 & 0.63 & 0.58 \\
\bottomrule
\end{tabularx}
\end{table}

\subsection{Semantic Event Characterisation}

In addition to object-level event detection, we evaluated the system's ability to characterise detected events through instance-level descriptors and class-level semantic categories. For instance-level characterisation, we evaluated the multimodal encoder's ability to infer object multiplicity using label-conditioned prompts that distinguished single from multiple instances of the detected event class. Multiplicity scores were computed only for frames that were first classified at the object level; frames not assigned an object label did not proceed to descriptor evaluation. Across the prerecorded bag streams used in the study, five object pairs were present: two pairs of fire extinguishers, two pairs of helmets, and one pair of ropes. No paired objects were present in the real-robot environments.\smallskip

Table~\ref{tab:multiplicity_detection} summarises recall and precision for multiplicity detection across object categories. For fire extinguishers and helmets, multiplicity detection achieved consistent recall (0.77 for both categories) and high precision (0.68 and 0.96, respectively). The rope pair was not detected at the object level in any run and therefore did not contribute to multiplicity recall. Nevertheless, frames containing a single coiled rope frequently produced high multiplicity scores, accounting for approximately 92\% of multiplicity false positives.

\begin{table}[t]
\centering
\caption{Multiplicity detection performance across object categories. Recall is calculated for pairs detected at the object level, while overall precision includes false-positive multiplicity detections from single objects.}
\label{tab:multiplicity_detection}
\scriptsize
\begin{tabular}{lccc}
\toprule
\textbf{Object} & \textbf{\# Pairs} & \textbf{Recall} & \textbf{Precision} \\
\midrule
Extinguisher & 2 & 0.77 & 0.68 \\
Helmet       & 2 & 0.77 & 0.96 \\
Rope         & 1 (not detected at object level) & -- & -- \\
\midrule
\textbf{Total (eligible pairs)} & \textbf{4} & \textbf{0.77} & \textbf{0.36} \\
\bottomrule
\end{tabular}

\vspace{0.5em}
\footnotesize{
Multiplicity scores are computed only for frames successfully classified at the object level. 
The rope pair was not detected during initial classification and therefore did not receive a multiplicity score; 
however, false positive rope multiplicity detections are included in the overall precision.
}
\end{table}

At the class level, semantic characterisation was evaluated through the categorisation of participant-defined event classes. Guided by the researcher-provided mission description, which identified human survivors and robot safety as primary objectives, all hazard-sign classes introduced by participants were automatically categorised as \emph{critical}. These categories were subsequently used by the Communication Mapping Policy to determine how detected events were presented to supervisors.\smallskip

\subsection{Response Prioritisation}

\begin{figure}
    \centering
    \includegraphics[width=1\linewidth]{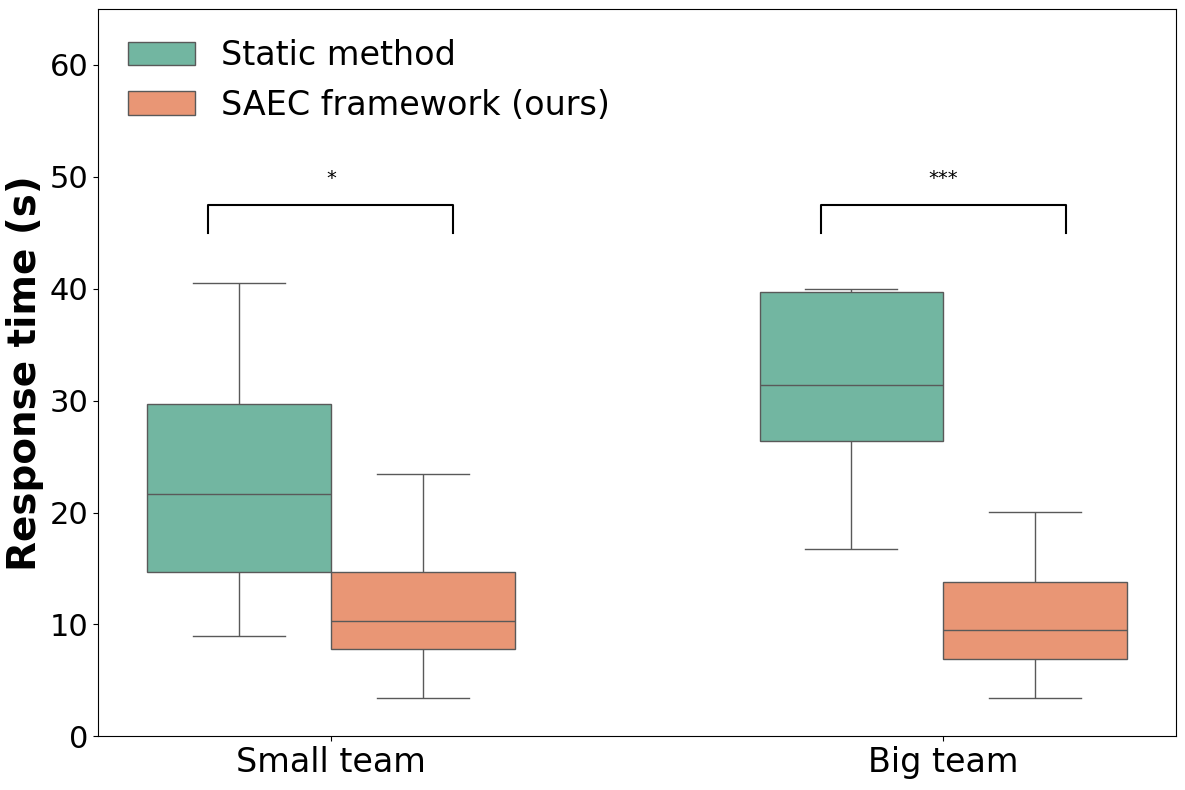}
    \caption{Response times to critical alerts comparing the SAEC framework and static baseline, separated by team size. Boxplots show response-time distributions for the small-team and large-team phases ($N=14$). Brackets indicate significant differences between conditions (* $p_{\mathrm{Holm}}<0.05$, *** $p_{\mathrm{Holm}}<0.001$; paired $t$-tests).}
    \label{fig:critical_response_times}
\end{figure}

To evaluate supervisory response prioritisation, we analysed participant response times to critical events, descriptor-highlighted events, and robot operational status changes. Across all participant runs, the two conditions generated similar numbers of event notifications, with slightly fewer under SAEC ($M=48.4$, $SD=6.71$) than under the static baseline ($M=55.0$, $SD=4.87$). One participant was excluded from all response-time analyses due to a headphone malfunction that prevented auditory notifications from being delivered, leaving 14 participants for these analyses. Critical events were defined as those relevant to the primary supervisory tasks of confirming survivor detections and maintaining team safety. In the static condition, these comprised survivor detections, whereas in the SAEC condition, they additionally included participant-defined hazard-sign classes categorised as critical through the Event Characterisation Policy. Figure~\ref{fig:critical_response_times} compares response times to critical alerts across conditions. Responses were significantly faster with the SAEC framework than with the static baseline in both the small-team and large-team phases (Holm-corrected paired $t$-tests, $p<0.05$), with a larger observed difference in the large-team phase ($p<0.001$).\smallskip

Because the critical-event populations differed between conditions, we additionally examined response times restricted to survivor detections. In the small-team phase, mean response times were 27.02~s ($SD=17.93$) with SAEC and 24.77~s ($SD=13.19$) with the static baseline. In the large-team phase, the corresponding means were 20.03~s ($SD=10.93$) and 38.54~s ($SD=20.66$), respectively. A two-way repeated-measures ANOVA revealed a significant interaction between condition and team-size phase ($F(1,13)=8.10$, $p=0.014$, $\eta_p^2=0.384$). Neither the main effect of condition ($p=0.138$) nor team-size phase ($p=0.248$) was statistically significant. Holm-corrected follow-up paired comparisons showed significantly faster responses with SAEC during the large-team phase ($p_{\mathrm{Holm}}=0.042$, $d_z=-0.70$), but no significant difference during the small-team phase ($p_{\mathrm{Holm}}=0.688$, $d_z=0.11$). A Wilcoxon signed-rank test on participant-level interaction contrasts supported this finding ($W=11$, $p=0.007$). These results indicate that the response-time advantage in the large-team phase persists when comparing the same event class across conditions.\smallskip

\begin{figure}
    \centering
    \includegraphics[width=1\linewidth]{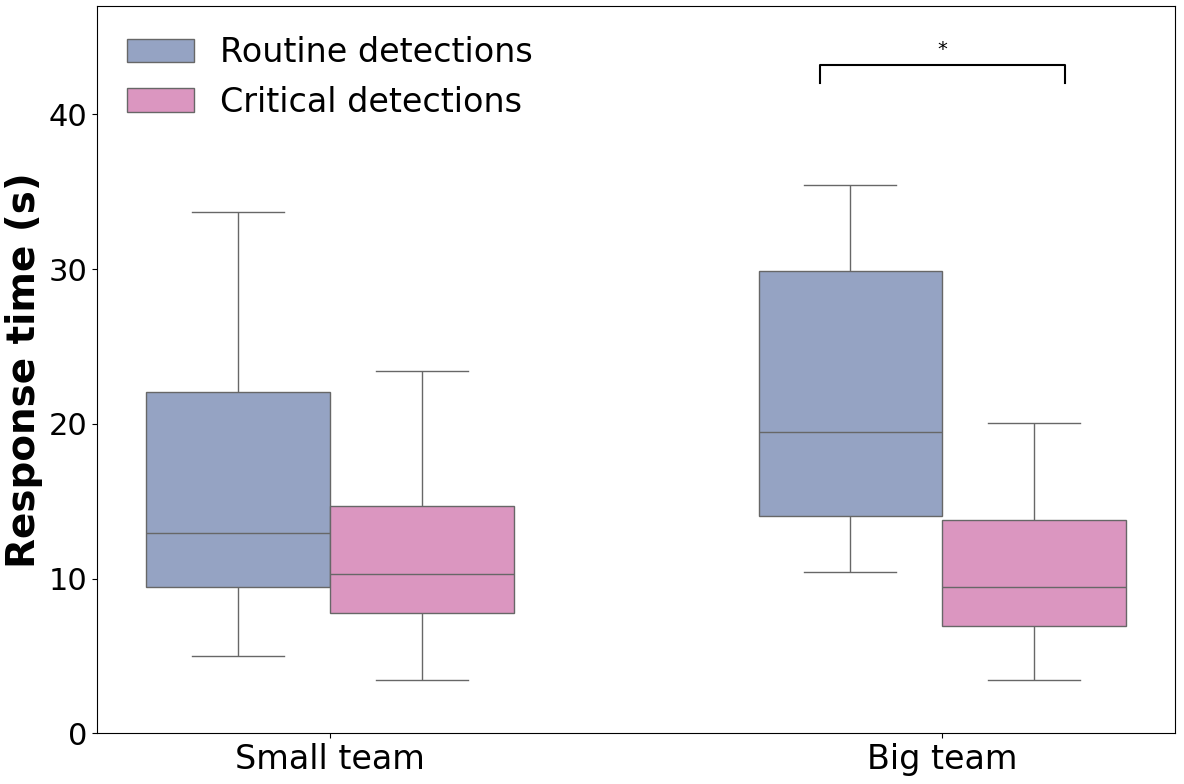}
     \caption{Response times within the SAEC framework, separated by event type (routine vs.\ critical) and team size. Boxplots show response-time distributions for each group ($N=14$). The bracket indicates significantly faster responses to critical than routine alerts in the large-team phase (* $p_{\mathrm{Holm}}=0.016$, follow-up comparison from the linear mixed-effects analysis).}
    \label{fig:adaptive_response_times}
\end{figure}

To further examine response prioritisation, we analysed responses within the SAEC condition as a function of event type and team size. A linear mixed-effects model revealed a significant interaction between event type (routine vs.\ critical) and team size ($p=0.047$). As shown in Figure~\ref{fig:adaptive_response_times}, no significant difference between responses to critical and routine events was observed during the small-team phase. In contrast, during the large-team phase, responses to critical alerts were significantly faster than responses to routine alerts (Holm-corrected $p=0.016$). No comparable significant prioritisation effect was observed in the static condition.\smallskip

We additionally examined the influence of descriptor-based multiplicity cues on supervisory responses. A mixed-effects analysis identified a significant interaction between event multiplicity and team size. However, follow-up comparisons did not reach statistical significance after correction, providing limited evidence of a distinct behavioural effect of multiplicity highlighting.\smallskip

Finally, we examined whether responses to robot operational status changes differed between conditions. No statistically significant difference was observed, with mean response times of $32$\,s and $35$\,s in the static and SAEC conditions, respectively.

\subsection{Team Task Performance}

Table~\ref{tab:team_performance} summarises team-level performance metrics averaged across participants. All comparisons were evaluated using paired analyses, which account for inter-individual variability across participants. Participants using the SAEC condition reported significantly more artifacts overall than those using the static baseline detector ($M = 18.4$ vs.\ $14.3$, paired $t$-test, $p < 0.001$). This increase is consistent with the higher recall observed for the language-guided detector, suggesting that improved detection performance contributed to greater artifact reporting during the mission. No statistically significant differences were observed in the numbers of false positives erroneously confirmed or true positives incorrectly rejected. Participants also issued similar numbers of waypoint sequences to the real robot, with means of 3.0 and 2.9 out of four available sequences in the SAEC and static conditions, respectively.

\begin{table}[t]
\centering
\caption{Team task performance metrics averaged across participants (N=15). Bold indicates a statistically significant difference between conditions ($p < 0.001$).}
\label{tab:team_performance}
\scriptsize
\begin{tabular}{lcc}
\toprule
\textbf{Metric} & \textbf{Static method} & \textbf{SAEC framework} \\
\midrule
Artifacts reported & 14.3 & \textbf{18.4} \\
False positives confirmed & 0.60 & 0.47 \\
True positives rejected & 0.40 & 0.07 \\
Waypoint sequences issued & 2.9 & 3.0 \\
\bottomrule
\end{tabular}
\end{table}

\subsection{Cognitive and Subjective Factors}

\begin{figure}
    \centering
    \includegraphics[width=1\linewidth]{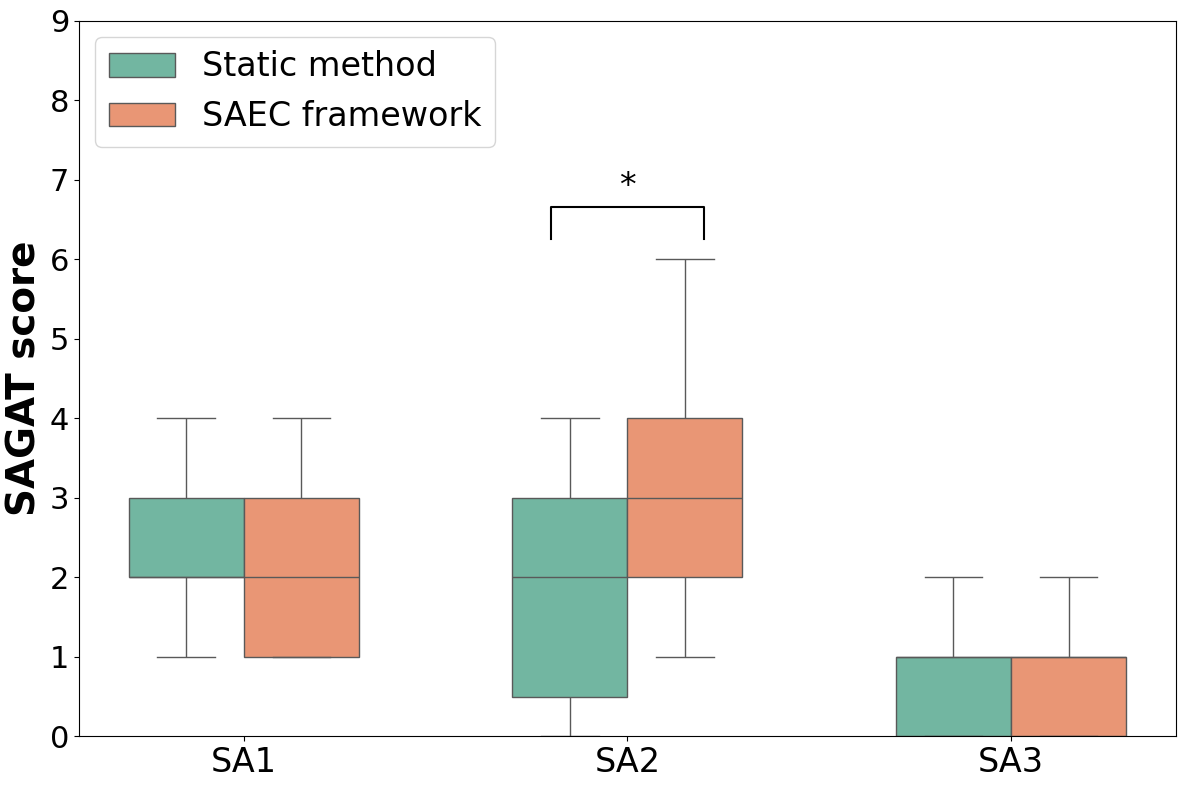}
    \caption{SAGAT scores grouped by the three levels of situation awareness: perception (SA1), comprehension (SA2), and projection (SA3), comparing the SAEC and static conditions. The bracket indicates significantly higher comprehension-level scores with SAEC (* $p_{\mathrm{Holm}}=0.044$, paired $t$-test with Holm--Bonferroni correction across the three SA levels). No significant differences were observed at SA1 or SA3.}
    \label{fig:sagat_scores}
\end{figure}

To assess the cognitive outcomes of the SAEC framework, we analysed situation awareness using SAGAT and subjective workload using NASA--TLX. Figure~\ref{fig:sagat_scores} shows SAGAT scores grouped by the three canonical levels of situation awareness. Comprehension-level (SA2) scores were significantly higher with the SAEC framework ($M=3.27$, $SD=1.94$) than with the static baseline ($M=1.67$, $SD=1.35$; paired $t$-test, $t(14)=2.78$, $p_{\mathrm{Holm}}=0.044$, $d_z=0.72$), following Holm--Bonferroni correction across the three SA levels. A non-parametric sensitivity analysis using Wilcoxon signed-rank tests supported this result, with the SA2 improvement remaining statistically significant following Holm--Bonferroni correction ($W=17.0$, $p_{\mathrm{Holm}}=0.040$). No statistically significant differences were observed at the perception (SA1) or projection (SA3) levels.\smallskip

Overall subjective workload, measured using NASA--TLX, was lower on average with SAEC ($M=72.13$, $SD=16.60$) than with the static baseline ($M=77.33$, $SD=14.50$), although this difference was not statistically significant (paired $t$-test, $t(14)=-1.63$, $p=0.126$, $d_z=-0.42$). Descriptive scores favoured SAEC across all six NASA--TLX subscales, with lower scores indicating more favourable outcomes, including on the reverse-coded performance subscale. The strongest statistical evidence for a difference was observed in self-rated performance, although this comparison did not reach statistical significance ($p=0.061$, $d_z=-0.53$).

Participants additionally reported their subjective preferences across conditions. More participants indicated that the SAEC framework better supported awareness of the mission state (10 vs.\ 3, with 2 indicating no preference), was easier to manage (7 vs.\ 4, with 4 indicating no preference), and would be their preferred method for longer missions (10 vs.\ 4, with 1 indicating no preference).

\section{Discussion}
\label{sec:discussion}

This study evaluated the SAEC framework for multi-robot supervision in a real-world deployment, examining its effects on event detection performance, supervisory response prioritisation, and situation awareness relative to a static baseline detector. The evaluation also investigated the framework's capabilities for runtime event definition and semantic event characterisation, providing insight into how supervisors can configure and interpret mission-relevant events through natural-language interaction. Across detection, supervisory, and cognitive measures, the results indicate that integrating language-guided event detection with semantic characterisation and event-dependent communication can improve detection accuracy, support prioritisation of critical events under increased supervisory load, and enhance comprehension-level situation awareness.\smallskip

\textbf{Event Detection and Characterisation}. Consistent with \textbf{H1}, the SAEC framework achieved significantly higher recall and precision than the static baseline in the deployment environment, despite relying on natural-language artifact descriptions rather than task-specific retraining. While the baseline detector had been fine-tuned on a large, curated SubT dataset, its performance in the study environment was lower than previously reported SubT performance \cite{Kottege2024}. Differences in lighting, terrain, and object appearance may have contributed to this reduction, highlighting the potential sensitivity of task-specific detectors to changes in deployment conditions. In contrast, the language-guided detection approach achieved stronger performance using artifact descriptions taken from the DARPA specifications \cite{DARPA2021} and a short mission-context description provided by the researcher. These findings suggest that language-guided event detection can provide a flexible alternative to task-specific retraining when operating in unfamiliar environments.\smallskip

Beyond the detection performance evaluated in H1, the Event Definition Policy enabled participants to introduce new event classes during operation using natural-language input. The majority of participants created a hazard-sign class, and these user-defined classes achieved high precision, suggesting that the generated event representations, including exclusionary descriptions, were sufficiently discriminative to limit false positives for previously unseen concepts. Although object-level recall for hazard signs was lower than for predefined artifacts, this was partly attributable to task structure: hazard signs were intentionally clustered within hazardous regions, and duplicate suppression reduced repeated detections of colocated signs. When evaluated at the task-relevant level of hazardous regions rather than individual signs, recall increased substantially. More detailed participant descriptions incorporating richer semantic descriptions, such as colour cues or contextual location information, achieved higher detection accuracy. These findings reinforce the role of event definition as a supervisory control mechanism, demonstrating how the effectiveness of user-driven adaptation depends on the specificity of the supplied descriptions. However, the relatively short experimental runs provided limited opportunities for iterative refinement, suggesting that longer missions or repeated deployments may be needed to fully evaluate the benefits of progressive adaptation.\smallskip

The Event Characterisation Policy was evaluated through multiplicity as a representative instance-level semantic descriptor and criticality as a class-level category. Multiplicity classification achieved relatively high recall and precision for visually discrete objects such as extinguishers and helmets, but was less reliable for visually ambiguous objects. In particular, coiled rope frequently produced high multiplicity scores despite corresponding to a single object under the task definition, likely because its overlapping strands resemble multiple instances. These findings illustrate both the potential and limitations of descriptor-based semantic characterisation. While descriptors can enrich detected events with task-relevant information beyond categorical labels, their reliability depends on the correspondence between visual structure and the intended semantic interpretation. Addressing such ambiguities may require additional contextual information, alternative descriptor formulations, or explicit user guidance. At the class level, all participant-defined hazard-sign classes were automatically categorised as critical, enabling their subsequent prioritisation through the Communication Mapping Policy. Together, these results provide initial evidence of the feasibility of semantic event characterisation, while highlighting the need to evaluate additional descriptors and more diverse event classes.\smallskip

\textbf{Event Prioritisation and Supervisory Response}. Consistent with \textbf{H2}, the SAEC framework supported significantly faster responses to critical events than the static baseline, with a larger observed advantage during the large-team phase. This pattern is consistent with selective prioritisation of critical events rather than a uniform acceleration of responses. When supervising a small robot team, response times to routine and critical alerts were similar within the SAEC condition, suggesting that selective prioritisation was less apparent under lower supervisory load. However, as team size increased and event rates rose, participants responded significantly faster to critical alerts than to routine alerts within the SAEC condition, and faster than to critical alerts in the static baseline condition. This occurred despite identical task instructions in both conditions, suggesting that semantic highlighting and multimodal cues helped critical events stand out under increased supervisory demands. A sensitivity analysis restricted to survivor detections further demonstrated that the response-time advantage during the large-team phase persisted when comparing a common event class across conditions. The significant interaction between condition and team-size phase provides evidence that the relative performance of the two systems differed between phases. However, because the large-team phase always followed the small-team phase, this interaction cannot be attributed exclusively to increased team size or supervisory workload. In contrast, the static baseline showed no significant evidence of selective prioritisation. Response times increased with team size, but routine and critical alerts slowed at comparable rates. These findings suggest that coupling the semantic categories provided by the Event Characterisation Policy with the event-dependent notifications of the Communication Mapping Policy can support prioritisation of mission-critical events under higher supervisory load.\smallskip

The effects of secondary communication cues, such as multiplicity highlighting, were less pronounced. Although the interaction between event multiplicity and team size was significant, follow-up comparisons did not reach significance after correction. This may reflect the experimental instructions, which explicitly emphasised prioritising critical events over other event attributes, potentially reducing participants' attention to multiplicity cues. Furthermore, responses to changes in the real robot's operational status did not differ significantly between conditions, suggesting that the additional event-related cues did not produce a detectable reduction in attention to other supervisory responsibilities. Together, these findings suggest that the framework primarily influenced responses to mission-critical events, while providing limited evidence of additional behavioural effects from secondary descriptors.\smallskip

\textbf{Situation Awareness, Workload, and Team Performance}. \textbf{H3} was partially supported, with the SAEC framework producing significantly higher comprehension-level situation awareness (SA2), although no significant differences were observed for perception (SA1) or projection (SA3). This pattern is consistent with the intended role of the framework, which emphasises interpretation and prioritisation of event information rather than increasing perceptual input or providing explicit predictive guidance. Several SA2 questions directly reflected information emphasised by the SAEC framework, including identification of hazardous regions, recall of detected survivors, and recognition of events involving multiple objects. In these cases, semantic highlighting and multimodal cues may have helped participants integrate disparate observations and develop a more coherent understanding of the evolving mission state.\smallskip

Importantly, the improvement in comprehension-level situation awareness was not accompanied by a statistically significant increase in perceived workload. NASA-TLX scores were similarly high across both conditions, reflecting the demands of multi-robot supervision, although the absence of a significant difference does not establish workload equivalence. Moreover, participants issued similar numbers of waypoint sequences and showed no statistically significant difference in the time taken to issue new sequences following changes in the real robot's operational status, suggesting that the additional event cues did not produce a detectable reduction in attention to other supervisory responsibilities.\smallskip

At the team level, participants reported more artifacts when using the SAEC framework, consistent with the higher recall of the underlying language-guided detector. This increase was not accompanied by statistically significant differences in false confirmations, incorrect rejection of true detections, or waypoint issuance behaviour. Together, these findings suggest that the integrated framework can improve event detection, critical-event responsiveness, and comprehension-level situation awareness without evidence of a corresponding deterioration in other measured aspects of supervisory performance.\smallskip

\textbf{Limitations}
Several limitations of this work should be considered when interpreting the results. Several of these limitations reflect deliberate experimental design choices intended to preserve control and interpretability, rather than inherent constraints of the proposed framework. The instantiation of semantic event characterisation was intentionally limited to a single instance-level descriptor: \emph{multiplicity}. While the framework is designed to support a broader set of descriptors capturing diverse aspects of event relevance, evaluating multiple descriptors concurrently would have increased task complexity and reduced interpretability. Future research should evaluate a more open-ended set of event descriptors. Semantic characterisation accuracy via the multiplicity descriptor also varied across object categories, highlighting a nuance of language-driven interpretation that allows flexible adaptation at the cost of semantic ambiguity. Overall, the results demonstrate the feasibility of descriptor-based characterisation, but do not generalise to all possible descriptor definitions or domains. Additionally, participants were explicitly instructed to prioritise critical events, which may have reduced behavioural sensitivity to secondary descriptor-based event highlighting. Although an interaction between multiplicity and team size was observed, corrected follow-up comparisons did not reach statistical significance, providing limited evidence of a distinct behavioural effect. The influence of secondary descriptors may therefore depend on task framing and mission demands, warranting further investigation in settings where such attributes are more directly relevant to supervisory objectives.\smallskip

The experimental comparison evaluated the integrated SAEC framework rather than isolating the contributions of individual policies. Consequently, improvements in supervisory responses and situation awareness cannot be attributed exclusively to event characterisation or communication mapping. Additionally, the large-team phase always followed the small-team phase, meaning that effects associated with team size cannot be fully separated from potential effects of mission progression or time on task. Future studies could employ counterbalanced team-size phases and targeted ablation experiments to distinguish these effects and isolate the contributions of individual policies. The duration of each experimental run was also relatively short (approximately 6 minutes). As a result, opportunities for iterative refinement of event definitions, particularly exclusionary classes, were limited. While most participants introduced new event classes during operation, exclusionary refinements were often introduced partway through the task, reducing their potential impact on detection metrics. Similarly, no participants attempted to redefine the initial artifact definitions. Detection performance may depend on the quality of these definitions, and the present study therefore did not establish whether supervisors can identify inadequate system- or user-generated definitions and refine them to improve subsequent detection performance. Longer-duration missions or repeated sessions would provide greater opportunity to evaluate this iterative refinement process and the cumulative effects of user learning.\smallskip

A further limitation concerns the interaction between event definitions under shared softmax normalisation. Introducing new inclusionary or exclusionary descriptions changes the normalised scores of existing classes, potentially suppressing previously detectable events when a fixed detection threshold is maintained. Although this mechanism enables exclusionary descriptions to reduce false positives, it may also introduce unintended changes in recall for unrelated event classes. The present study did not isolate these effects, and future work should investigate how class-set modifications influence detection stability, including whether threshold recalibration or alternative scoring strategies can mitigate unintended suppression.\smallskip

The hybrid setup also placed some limits on the scope of the evaluation. Although prerecorded robot streams provided real-world observations through the same supervisory interface as the live robot, the additional robots followed fixed trajectories and could not respond to supervisory commands. The study therefore evaluated concurrent monitoring and event response, rather than the full range of interactions possible when supervising multiple independently operating physical robots.

\section{Conclusion}
\label{section:conclusion}

This paper presented the Semantic Adaptive Event-to-Communication (SAEC) framework, a policy-based approach to multi-robot supervision that integrates language-guided event detection, human-adaptive event definition, semantic event characterisation, and event-dependent communication within a unified pipeline. Building on language-guided detection, the framework enables supervisors to introduce and refine event classes through natural-language descriptions without retraining the underlying model. Detected events are further characterised using class-level semantic categories and instance-level descriptors, which inform how event information is communicated to supervisors. Together, these capabilities provide a mechanism for propagating changes in event definition through downstream event interpretation and communication.\smallskip

A real-world multi-robot user study demonstrated that SAEC achieved significantly higher detection recall and precision than a static baseline in a novel deployment environment. Participants also successfully introduced user-defined event classes during operation, achieving high detection precision without requiring retraining. The framework further supported class-level semantic characterisation through criticality and instance-level characterisation through multiplicity, although the reliability of the latter varied across object categories. At the supervisory level, participants responded significantly faster to critical events with SAEC, particularly during the large-team phase. Comprehension-level situation awareness was also significantly higher, while no significant differences were observed at the perception or projection levels. Participants reported more artifacts during the mission, with no statistically significant differences in overall perceived workload, erroneous confirmation or rejection of detections, or waypoint issuance behaviour. Together, these findings indicate that the integrated framework can improve important aspects of multi-robot supervisory performance.\smallskip

While the study demonstrated the potential benefits of the integrated framework, the experimental design did not isolate the contributions of individual policies. Furthermore, semantic characterisation was evaluated using a single instance-level descriptor, communication mappings were held fixed, and the relatively short missions provided limited opportunities for iterative event-definition refinement. Future work should investigate broader semantic descriptor sets, user-customisable communication mappings, and longer-duration deployments that allow supervisors to progressively refine event definitions in response to changing mission demands. Overall, the findings highlight the value of treating event definition, characterisation, and communication as interconnected components of a human-adaptive supervision system rather than independent design problems.

\section*{Acknowledgment}

This research was supported by Monash University and the Commonwealth Scientific and Industrial Research Organisation (CSIRO).

ChatGPT (OpenAI) was used to assist with manuscript drafting and language refinement throughout the article. All content was reviewed and verified by the authors.

\bibliographystyle{ieeetr_edited.tex}
\bibliography{bib.bib}

@InCollection{	  Hart1988,

  author	= {Sandra G Hart and Lowell E Staveland},
  title		= {Development of NASA-TLX (Task Load Index): Results of
		  Empirical and Theoretical Research},
  booktitle = {Human Mental Workload},
  editor = {P. A. Hancock and N. Meshkati},
  series = {Advances in Psychology},
  volume = {52},
  publisher = {North-Holland},
  pages = {139--183},
  year = {1988},
  doi = {10.1016/S0166-4115(08)62386-9}
}

@InProceedings{	  Attfield2024,

  author	= {Richard Attfield and Elizabeth Croft and Dana Kuli{\'c}},
  doi		= {10.1109/IROS58592.2024.10801305},
  isbn		= {9798350377705},
  issn		= {21530866},
  booktitle	= {IEEE International Conference on Intelligent Robots and
		  Systems},
  pages		= {8802-8809},
  publisher	= {Institute of Electrical and Electronics Engineers Inc.},
  title		= {A comparison of audible, visual, and multi-modal
		  communication for multi-robot supervision and situational
		  awareness},
  year		= {2024}
}

@Article{	  Al-Hussaini2024,

  author	= {Sarah Al-Hussaini and Yuxiang Guan and Jason M Gregory and
		  Kimberly Pollard and Peter Khooshabeh and Satyandra K
		  Gupta},
  doi		= {10.1145/3689828},
  issn		= {25739522},
  journal	= {ACM Transactions on Human-Robot Interaction},
  month		= {3},
  publisher	= {Association for Computing Machinery (ACM)},
  title		= {Assessing the Impact of Alerts on the Human Supervisor’s
		  Decision-Making Performance in Multi-Robot Missions},
  year		= {2024}
}

@Article{	  Hultin2019,

  author	= {Magnus Hultin and Karin Jonsson and Maria H{\"a}rgestam
		  and Marie Lindkvist and Christine Brulin},
  doi		= {10.1136/bmjopen-2019-029412},
  issn		= {20446055},
  issue		= {9},
  journal	= {BMJ Open},
  month		= {9},
  pmid		= {31515425},
  publisher	= {BMJ Publishing Group},
  title		= {Reliability of instruments that measure situation
		  awareness, team performance and task performance in a
		  simulation setting with medical students},
  volume	= {9},
  year		= {2019}
}

@Article{	  Hong2017,

  author	= {Ayoung Hong and Dong Gun Lee and Heinrich H. B{\"u}lthoff
		  and Hyoung Il Son},
  doi		= {10.1007/s12193-016-0230-y},
  issn		= {17838738},
  issue		= {1},
  journal	= {J. Multimodal User Interfaces},

  pages		= {67-80},
  publisher	= {Springer Verlag},
  title		= {Multimodal feedback for teleoperation of multiple mobile
		  robots in an outdoor environment},
  volume	= {11},
  year		= {2017}
}

@Article{	  Kottege2024,

  author	= {Navinda Kottege and Jason Williams and Brendan Tidd and
		  Fletcher Talbot and Ryan Steindl and Mark Cox and Dennis
		  Frousheger and Thomas Hines and Alex Pitt and Benjamin Tam
		  and Brett Wood and Lauren Hanson and Katrina Lo Surdo and
		  Tea Molnar and Matt Wildie and Kazys Stepanas and Gavin
		  Catt and Lachlan Tychsen-Smith and Dean Penfold and Les
		  Overs and Milad Ramezani and Kasra Khosoussi and Farid
		  Kendoul and Glenn Wagner and Duncan Palmer and Jack
		  Manderson and Corey Medek and Matthew O’Brien and
		  Shengkang Chen and Ronald Arkin},
  doi		= {10.55417/fr.2024010},
  issue		= {1},
  journal	= {Field Robotics},
  month		= {1},
  pages		= {313-359},
  publisher	= {Field Robotics Publication Society},
  title		= {Heterogeneous Robot Teams with Unified Perception and
		  Autonomy: How Team CSIRO Data61 Tied for the Top Score at
		  the DARPA Subterranean Challenge},
  volume	= {4},
  year		= {2024}
}

@TechReport{	  DARPA2021,
  author = {{DARPA}},
  institution = {Defense Advanced Research Projects Agency},
  title = {{DARPA} Subterranean Challenge: Artifacts Specification, Final Event},
  year = {2021},
  url = {https://www.darpa.mil/sites/default/files/SubT_Finals_Artifacts_Specification.pdf}
}

@Article{	  Elhafsi2023,

  author	= {Amine Elhafsi and Rohan Sinha and Christopher Agia and
		  Edward Schmerling and Issa Nesnas and Marco Pavone},

  title		= {Semantic Anomaly Detection with Large Language Models},
  journal = {Autonomous Robots},
  volume = {47},
  pages = {1035--1055},
  year = {2023},
  doi = {10.1007/s10514-023-10132-6}
}

@Article{	  Agha2021,

  author	= {Ali Agha and Kyohei Otsu and Benjamin Morrell and David D.
		  Fan and Rohan Thakker and Angel Santamaria-Navarro and
		  Sung-Kyun Kim and Amanda Bouman and Xianmei Lei and Jeffrey
		  Edlund and Muhammad Fadhil Ginting and Kamak Ebadi and
		  Matthew Anderson and Torkom Pailevanian and Edward Terry
		  and Michael Wolf and Andrea Tagliabue and Tiago Stegun
		  Vaquero and Matteo Palieri and Scott Tepsuporn and Yun
		  Chang and Arash Kalantari and Fernando Chavez and Brett
		  Lopez and Nobuhiro Funabiki and Gregory Miles and Thomas
		  Touma and Alessandro Buscicchio and Jesus Tordesillas and
		  Nikhilesh Alatur and Jeremy Nash and William Walsh and
		  Sunggoo Jung and Hanseob Lee and Christoforos Kanellakis
		  and John Mayo and Scott Harper and Marcel Kaufmann and
		  Anushri Dixit and Gustavo Correa and Carlyn Lee and Jay Gao
		  and Gene Merewether and Jairo Maldonado-Contreras and
		  Gautam Salhotra and Maira Saboia Da Silva and Benjamin
		  Ramtoula and Yuki Kubo and Seyed Fakoorian and Alexander
		  Hatteland and Taeyeon Kim and Tara Bartlett and Alex
		  Stephens and Leon Kim and Chuck Bergh and Eric Heiden and
		  Thomas Lew and Abhishek Cauligi and Tristan Heywood and
		  Andrew Kramer and Henry A. Leopold and Chris Choi and
		  Shreyansh Daftry and Olivier Toupet and Inhwan Wee and
		  Abhishek Thakur and Micah Feras and Giovanni Beltrame and
		  George Nikolakopoulos and David Shim and Luca Carlone and
		  Joel Burdick},
  journal	= {Journal of Field Robotics.},
  month		= {3},
  title		= {NeBula: Quest for Robotic Autonomy in Challenging
		  Environments; TEAM CoSTAR at the DARPA Subterranean
		  Challenge},
  url		= {http://arxiv.org/abs/2103.11470},
  year		= {2021}
}

@Article{	  Ohradzansky2021,

  author	= {Michael T. Ohradzansky and Eugene R. Rush and Danny G.
		  Riley and Andrew B. Mills and Shakeeb Ahmad and Steve
		  McGuire and Harel Biggie and Kyle Harlow and Michael J.
		  Miles and Eric W. Frew and Christoffer Heckman and J. Sean
		  Humbert},

  title		= {Multi-Agent Autonomy: Advancements and Challenges in
		  Subterranean Exploration},
  journal = {Field Robotics},
  volume = {2},
  pages = {1068--1104},
  year = {2022},
  doi = {10.55417/fr.2022035}
}

@Article{	  Terry2020,

  author	= {Edward Terry and Xianmei Lei and Benjamin Morrell and
		  Shreyansh Daftry and Ali-Akbar Agha-Mohammadi},
  journal	= {Robotics: Science and Systems XVI},
  title		= {Object and Gas Source Detection with Robotic Platforms in
		  Perceptually-Degraded Environments},
  year		= {2020}
}

@Article{	  Chung2022,

  author	= {Timothy H Chung and Viktor Orekhov and Angela Maio},
  doi		= {10.1146/annurev-control-062722},
  journal	= {Annu. Rev. Control Robot. Auton. Syst. 2023},

  pages		= {477-502},
  title		= {Into the Robotic Depths: Analysis and Insights from the
		  DARPA Subterranean Challenge},
  volume	= {6},
  url		= {https://doi.org/10.1146/annurev-control-062722-},
  year		= {2022}
}

@Article{	  Tranzatto2022,

  author	= {Marco Tranzatto and Mihir Dharmadhikari and Lukas
		  Bernreiter and Marco Camurri and Shehryar Khattak and Frank
		  Mascarich and Patrick Pfreundschuh and David Wisth and
		  Samuel Zimmermann and Mihir Kulkarni and Victor Reijgwart
		  and Benoit Casseau and Timon Homberger and Paolo De Petris
		  and Lionel Ott and Wayne Tubby and Gabriel Waibel and Huan
		  Nguyen and Cesar Cadena and Russell Buchanan and Lorenz
		  Wellhausen and Nikhil Khedekar and Olov Andersson and
		  Lintong Zhang and Takahiro Miki and Tung Dang and Matias
		  Mattamala and Markus Montenegro and Konrad Meyer and
		  Xiangyu Wu and Adrien Briod and Mark Mueller and Maurice
		  Fallon and Roland Siegwart and Marco Hutter and Kostas
		  Alexis},

  title		= {Team CERBERUS Wins the DARPA Subterranean Challenge:
		  Technical Overview and Lessons Learned},
  journal = {Field Robotics},
  volume = {4},
  pages = {249--312},
  year = {2024},
  doi = {10.55417/fr.2024009}
}

@InProceedings{	  Otsu2020,

  author	= {Kyohei Otsu and Scott Tepsuporn and Rohan Thakker and
		  Tiago Stegun Vaquero and Jeffrey A. Edlund and William
		  Walsh and Gregory Miles and Tristan Heywood and Michael T.
		  Wolf and Ali-akbar Agha-mohammadi},
  isbn		= {9781728127347},
  booktitle	= {IEEE Aerosp. Conf. Proc},
  note		= {2020 IEEE Aerospace Conference},
  publisher	= {IEEE},
  title		= {Supervised Autonomy for Communication-degraded
		  Subterranean Exploration by a Robot Team},
  year		= {2020}
}

@Article{	  Avetisyan2022,

  author	= {Lilit Avetisyan and Jackie Ayoub and Feng Zhou},
  doi		= {10.1016/j.trf.2022.07.010},
  issn		= {13698478},
  journal	= {Transp. Res. F: Traffic Psychol. Behav},

  month		= {8},
  note		= {Transportation Research Part F: Traffic Psychology and
		  Behaviour},
  pages		= {456-466},
  publisher	= {Elsevier Ltd},
  title		= {Investigating explanations in conditional and highly
		  automated driving: The effects of situation awareness and
		  modality},
  volume	= {89},
  year		= {2022}
}

@InProceedings{	  Zhu2023,

  author	= {Bin Zhu and Bin Lin and Munan Ning and Yang Yan and Jiaxi
		  Cui and HongFa Wang and Yatian Pang and Wenhao Jiang and
		  Junwu Zhang and Zongwei Li and Wancai Zhang and Zhifeng Li
		  and Wei Liu and Li Yuan},

  title		= {LanguageBind: Extending Video-Language Pretraining to
		  N-modality by Language-based Semantic Alignment},
  booktitle = {International Conference on Learning Representations (ICLR)},
  year = {2024}
}

@Article{	  Girdhar2023,
  author	= {Rohit Girdhar and Alaaeldin El-Nouby and Zhuang Liu and
		  Mannat Singh and Kalyan Vasudev Alwala and Armand Joulin
		  and Ishan Misra},
  journal	= {CVPR},
  title		= {IMAGEBIND: One Embedding Space To Bind Them All},
  url		= {https://facebookresearch.github.io/ImageBind},
  year		= {2023}
}

@Article{	  Gunn2005,
  author	= {Daniel V. Gunn and Joel S. Warm and W. Todd Nelson and
		  Donald A. Schumsky and Kevin J. Corcoran},
  issue		= {3},
  journal	= {HFES},
  note		= {Human Factors and Ergonomics Society},
  pages		= {488-497},
  title		= {Target Acquisition With UAVs: Vigilance Displays and
		  Advanced Cuing Interfaces},
  volume	= {47},
  year		= {2005}
}

@Article{	  Abich2017,

  author	= {Julian Abich and Daniel J. Barber},
  doi		= {10.1007/s12193-016-0237-4},
  issn		= {17838738},
  issue		= {2},
  journal	= {J. Multimodal User Interfaces},

  month		= {6},
  pages		= {211-225},
  publisher	= {Springer Verlag},
  title		= {The impact of human-robot multimodal communication on
		  mental workload, usability preference, and expectations of
		  robot behavior},
  volume	= {11},
  year		= {2017}
}

@Article{	  Dixon2005,
  author	= {Stephen R. Dixon and Christopher D. Wickens and Dervon
		  Chang},
  issue		= {3},
  journal	= {HFES},
  note		= {Human Factors and Ergonomics Society},
  pages		= {479-487},
  title		= {Mission Control of Multiple Unmanned Aerial Vehicles; A
		  Workload Analysis},
  volume	= {47},
  year		= {2005}
}

@Article{	  Wong2017,

  author	= {Choon Yue Wong and Gerald Seet},
  doi		= {10.1177/1729881417710463},
  issn		= {17298814},
  issue		= {3},
  journal	= {IJARS},

  month		= {6},
  note		= {International Journal of Advanced Robotic Systems},
  publisher	= {SAGE Publications Inc.},
  title		= {Workload, awareness and automation in multiple-robot
		  supervision},
  volume	= {14},
  year		= {2017}
}

@Article{	  Bazilinskyy2018,

  author	= {P. Bazilinskyy and S. M. Petermeijer and V. Petrovych and
		  D. Dodou and J. C.F. de Winter},
  doi		= {10.1016/j.trf.2018.04.001},
  issn		= {13698478},
  journal	= {Transp. Res. F: Traffic Psychol. Behav},

  month		= {7},
  note		= {Transportation Research Part F: Traffic Psychology and
		  Behaviour},
  pages		= {82-98},
  publisher	= {Elsevier Ltd},
  title		= {Take-over requests in highly automated driving: A
		  crowdsourcing survey on auditory, vibrotactile, and visual
		  displays},
  volume	= {56},
  year		= {2018}
}

@Article{	  Geitner2019,

  author	= {Claudia Geitner and Francesco Biondi and Lee Skrypchuk and
		  Paul Jennings and Stewart Birrell},
  doi		= {10.1016/j.trf.2019.06.011},
  issn		= {13698478},
  journal	= {Transp. Res. F: Traffic Psychol. Behav},

  month		= {8},
  note		= {Transportation Research Part F: Traffic Psychology and
		  Behaviour},
  pages		= {23-33},
  publisher	= {Elsevier Ltd},
  title		= {The comparison of auditory, tactile, and multimodal
		  warnings for the effective communication of unexpected
		  events during an automated driving scenario},
  volume	= {65},
  year		= {2019}
}

@Article{	  An2020,

  author	= {Yang An and Xiaocen Wang and Ronghe Chu and Bin Yue and
		  Liqun Wu and Jingjing Cui and Zhigang Qu},
  doi		= {10.1177/1475921719879071},
  issn		= {17413168},
  issue		= {4},
  journal	= {Structural Health Monitoring},

  month		= {7},
  pages		= {1151-1159},
  publisher	= {SAGE Publications Ltd},
  title		= {Event classification for natural gas pipeline safety
		  monitoring based on long short-term memory network and Adam
		  algorithm},
  volume	= {19},
  year		= {2020}
}

@InProceedings{	  Alferes2006,

  author	= {José Júlio Alferes and Gastón E. Tagni},
  doi		= {10.1109/SCW.2006.24},
  isbn		= {0769526810},
  booktitle	= {Proceedings - SCW 2006: IEEE Services Computing
		  Workshops},
  pages		= {65-72},
  title		= {Implementation of a complex event engine for the web},
  year		= {2006}
}

@InCollection{	  Branding1994,


  title		= {Rules in an Open System: The REACH Rule System},
  author = {Holger Branding and Alejandro P. Buchmann and Thomas Kudrass and J{\"u}rgen Zimmermann},
  booktitle = {Rules in Database Systems},
  publisher = {Springer},
  pages = {111--126},
  year = {1994}
}

@Book{		  Hinze2009,

  author	= {Annika Hinze and Kai Sachs and Alejandro Buchmann},
  isbn		= {9781605586656},
  pages		= {292},
  publisher	= {ACM},
  title		= {Event-Based Applications and Enabling Technologies},
  year		= {2009}
}

@PhDThesis{	  Schurr2007,
  author	= {Nathan Schurr},
  school	= {University of Southern California},
  title		= {TOWARD HUMAN-MULTIAGENT TEAMS},
  year		= {2007}
}

@Article{	  Endsley1995TowardSystems,

  author	= {M. R. Endsley},
  doi		= {10.1518/001872095779049543},
  issn		= {00187208},
  issue		= {1},
  journal	= {Hum. Factors},
  note		= {Human Factors},
  pages		= {32-64},
  title		= {Toward a theory of situation awareness in dynamic
		  systems},
  volume	= {37},
  year		= {1995}
}

@Article{	  Endsley1998,

  author	= {Mica R. Endsley and Stephen J. Selcon and Thomas D.
		  Hardiman and Darryl G. Croft},
  doi		= {10.1177/154193129804200119},
  issn		= {10711813},
  journal	= {Proceedings of HFES},
  note		= {Proceedings of the Human Factors and Ergonomics Society},
  pages		= {82-86},
  publisher	= {Human Factors and Ergonomics Society, Inc.},
  title		= {Comparative analysis of SAGAT and SART for evaluations of
		  situation awareness},
  volume	= {1},
  year		= {1998}
}

@Article{	  Chen2011,

  author	= {Jessie Y.C. Chen and Michael J. Barnes and Michelle
		  Harper-Sciarini},
  doi		= {10.1109/TSMCC.2010.2056682},
  issn		= {10946977},
  issue		= {4},
  journal	= {IEEE SMC C},

  month		= {7},
  note		= {IEEE Transactions on Systems, Man and Cybernetics Part C:
		  Applications and Reviews},
  pages		= {435-454},
  title		= {Supervisory control of multiple robots: Human-performance
		  issues and user-interface design},
  volume	= {41},
  year		= {2011}
}

@InProceedings{	  Johnson2008,

  author	= {Matthew Johnson and Paul J. Feltovich and Jeffrey M.
		  Bradshaw and Larry Bunch},
  doi		= {10.1109/POLICY.2008.37},
  isbn		= {9780769531335},
  booktitle	= {Proceedings - 2008 IEEE Workshop on Policies for
		  Distributed Systems and Networks, POLICY 2008},
  pages		= {231-232},
  title		= {Demonstrating human-robot coordination through dynamic
		  regulation},
  year		= {2008}
}

@PhDThesis{	  KarenPetersen2014,
  author	= {Karen Petersen},
  school	= {T.U. Darmstadt},
  note		= {Technische Universitat Darmstadt},
  title		= {General Concepts for Human Supervision of Autonomous Robot
		  Teams},
  year		= {2014}
}

@Article{	  Hu2022,
  author	= {Hu, Xiangyu and Ma, Wanlun and Chen, Chao and Wen, Sheng
		  and Zhang, Jun and Xiang, Yang and Fei, Gaolei},
  title		= {Event detection in online social network: Methodologies,
		  state-of-art, and evolution},
  journal	= {Computer Science Review},
  volume	= {46},
  pages		= {100500},
  year		= {2022},
  doi		= {10.1016/j.cosrev.2022.100500}
}

@InProceedings{	  Franzel2021,

  author	= {Felix Franzel and Thomas Eiband and Dongheui Lee},
  doi		= {10.1109/HUMANOIDS47582.2021.9555677},
  isbn		= {9781728193724},
  issn		= {21640580},
  booktitle	= {IEEE-RAS International Conference on Humanoid Robots},
  pages		= {376-383},
  publisher	= {IEEE Computer Society},
  title		= {Detection of Collaboration and Collision Events during
		  Contact Task Execution},
  volume	= {2021-July},
  year		= {2021}
}

@Misc{		  ChirayilNandakumar2024,

  author	= {Shivoh Chirayil Nandakumar and Daniel Mitchell and Mustafa
		  Suphi Erden and David Flynn and Theodore Lim},
  doi		= {10.3390/s24041330},
  issn		= {14248220},
  issue		= {4},
  journal	= {Sensors},

  month		= {2},
  pmid		= {38400491},
  publisher	= {Multidisciplinary Digital Publishing Institute (MDPI)},
  title		= {Anomaly Detection Methods in Autonomous Robotic Missions},
  volume	= {24},
  year		= {2024}
}

@InProceedings{	  Willibald2025,

  author	= {Christoph Willibald and Daniel Sliwowski and Dongheui
		  Lee},

  title		= {Multimodal Anomaly Detection with a Mixture-of-Experts},
  booktitle = {IEEE/RSJ International Conference on Intelligent Robots and Systems (IROS)},
  pages = {20020--20027},
  year = {2025},
  doi = {10.1109/IROS60139.2025.11245878}
}

@Article{	  Senaratne2025,

  author	= {Hashini Senaratne and Leimin Tian and Pavan Sikka and
		  Jason Williams and David Howard and Dana Kuli{\'c} and
		  Cécile Paris},

  title		= {A Framework for Dynamic Situational Awareness in Human
		  Robot Teams: An Interview Study},
  journal = {ACM Transactions on Human-Robot Interaction},
  volume = {15},
  number = {1},
  note = {Article 5},
  year = {2025},
  doi = {10.1145/3743693}
}

@Misc{		  Afyouni2022,

  author	= {Imad Afyouni and Zaher Al Aghbari and Reshma Abdul
		  Razack},
  doi		= {10.1016/j.inffus.2021.10.013},
  issn		= {15662535},
  journal	= {Information Fusion},

  month		= {3},
  pages		= {279-308},
  publisher	= {Elsevier B.V.},
  title		= {Multi-feature, multi-modal, and multi-source social event
		  detection: A comprehensive survey},
  volume	= {79},
  year		= {2022}
}

@Article{	  Amershi2014,
  author	= {Amershi, Saleema and Cakmak, Maya and Knox, W. Bradley and
		  Kulesza, Todd},
  title		= {Power to the People: The Role of Humans in Interactive
		  Machine Learning},
  journal	= {AI Magazine},
  volume	= {35},
  number	= {4},
  pages		= {105-120},
  doi		= {https://doi.org/10.1609/aimag.v35i4.2513},
  url		= {https://onlinelibrary.wiley.com/doi/abs/10.1609/aimag.v35i4.2513},
  eprint	= {https://onlinelibrary.wiley.com/doi/pdf/10.1609/aimag.v35i4.2513},

  year		= {2014}
}

@Article{	  Holzinger2016,

  author	= {Andreas Holzinger},
  doi		= {10.1007/s40708-016-0042-6},
  issn		= {21984026},
  issue		= {2},
  journal	= {Brain Informatics},

  month		= {6},
  pages		= {119-131},
  publisher	= {Springer Berlin Heidelberg},
  title		= {Interactive machine learning for health informatics: when
		  do we need the human-in-the-loop?},
  volume	= {3},
  year		= {2016}
}

@Article{	  Cakmak2012,
  author	= {Maya Cakmak and Andrea Lockerd Thomaz},
  isbn		= {9781450310635},
  journal	= {HRI 2012},
  publisher	= {IEEE},
  title		= {Designing Robot Learners that Ask Good Question},
  year		= {2012}
}

@Article{	  Murphy2004,
  author	= {Robin Roberson Murphy},
  title		= {Human-robot Interaction in Rescue Robotics},
  journal	= {IEEE Transactions on Systems, Man and Cybernetics Part C:
		  Applications and Reviews},
  volume	= {34},
  number	= {2},
  pages		= {138--153},
  year		= {2004},
  month		= may,
  issn		= {1094-6977},
  doi		= {10.1109/TSMCC.2004.826267}
}

@Article{	  Jo2024,
  author	= {Wonse Jo and Ruiqi Wang and Baijian Yang and Dan Foti and
		  Mo Rastgaar and Byung-Cheol Min},
  title		= {Cognitive Load-based Affective Workload Allocation for
		  Multi-human Multi-robot Teams},
  journal	= {arXiv preprint arXiv:2303.10465},
  year		= {2024},
  url		= {https://arxiv.org/abs/2303.10465}
}

@Article{	  Li2026,
  author	= {Peihan Li and Zijian An and Shams Abrar and Lifeng Zhou},

  title		= {Large Language Models for Multi-Robot Systems: A Survey},
  journal = {Autonomous Robots},
  volume = {50},
  note = {Article 30},
  year = {2026},
  doi = {10.1007/s10514-026-10257-4}
}

@Article{	  Borate2025,
  author	= {Borate, Suraj and Rai B, Bhavish and Pardeshi, Vipul and
		  Vadali, Madhu},
  title		= {{CoMuRoS} - An {LLM}-based generalizable hierarchical task
		  planning and execution framework for heterogeneous robot
		  teams with event-driven re-planning},
  journal	= {Frontiers in Robotics and AI},
  volume	= {13},
  pages		= {1843313},
  year		= {2026},
  doi		= {10.3389/frobt.2026.1843313}
}

@Article{	  Kleiner2007,
  author	= {Kleiner, Alexander and Dornhege, Christian},
  title		= {Real-time localization and elevation mapping within urban
		  search and rescue scenarios},
  journal	= {Journal of Field Robotics},
  volume	= {24},
  number	= {8-9},
  pages		= {723--745},
  year		= {2007},
  month		= aug,
  doi		= {10.1002/rob.20208},
  issn		= {1556-4959},

}

@InCollection{	  Wickens2008,
  author	= {Wickens, Christopher D. and McCarley, Jason S. and
		  Alexander, Andrew L. and Thomas, Lynda C. and Ambinder,
		  Michael and Zheng, Shumei},
  title		= {Attention--Situation Awareness (A-SA) Model of Pilot
		  Error},
  booktitle	= {Human Performance Modeling in Aviation},
  editor	= {Foyle, David C. and Hooey, Brian L.},
  publisher	= {CRC Press/Taylor \& Francis},
  address	= {Boca Raton, FL},
  year		= {2008}
}

@InProceedings{	  Doroodgar2010,
  author	= {Doroodgar, Barzin and Ficocelli, Maurizio and Mobedi,
		  Babak and Nejat, Goldie},
  title		= {The Search for Survivors: Cooperative Human-Robot
		  Interaction in Search and Rescue Environments using
		  Semi-Autonomous Robots},
  booktitle	= {2010 IEEE International Conference on Robotics and
		  Automation (ICRA)},
  year		= {2010},
  month		= may,
  pages		= {2858--2863},
  publisher	= {IEEE},
  isbn		= {9781424450404}
}

@InProceedings{	  Sinha2024,
  author	= {Sinha, Rohan and Elhafsi, Amine and Agia, Christopher and
		  Foutter, Matt and Schmerling, Edward and Pavone, Marco},
  title		= {Real-Time Anomaly Detection and Reactive Planning with
		  Large Language Models},
  booktitle	= {Proceedings of Robotics: Science and Systems},
  year		= {2024},
  doi		= {10.15607/RSS.2024.XX.114}
}

@InProceedings{	  Liu2024GroundingDINO,
  author	= {Liu, Shilong and Zeng, Zhaoyang and Ren, Tianhe and Li,
		  Feng and Zhang, Hao and Yang, Jie and Jiang, Qing and Li,
		  Chunyuan and Yang, Jianwei and Su, Hang and Zhu, Jun and
		  Zhang, Lei},
  title		= {{Grounding DINO}: Marrying {DINO} with Grounded
		  Pre-Training for Open-Set Object Detection},
  booktitle	= {Computer Vision -- ECCV 2024},
  pages		= {38--55},
  year		= {2024},
  doi		= {10.1007/978-3-031-72970-6_3}
}

@InProceedings{	  Wang2025YOLOE,
  author	= {Wang, Ao and Liu, Lihao and Chen, Hui and Lin, Zijia and
		  Han, Jungong and Ding, Guiguang},
  title		= {{YOLOE}: Real-Time Seeing Anything},
  booktitle	= {Proceedings of the IEEE/CVF International Conference on
		  Computer Vision (ICCV)},
  pages		= {24591--24602},
  year		= {2025},
  doi		= {10.1109/ICCV51701.2025.02280}
}

@Article{	  Ruan2025Framework,
  author	= {Ruan, Tianshu and Ramesh, Aniketh and Wang, Hao and
		  Johnstone-Morfoisse, Alix and Altindal, Gokcenur and
		  Norman, Paul and Nikolaou, Grigoris and Stolkin, Rustam and
		  Chiou, Manolis},
  title		= {A Framework for Semantics-Based Situational Awareness
		  During Mobile Robot Deployments},
  journal	= {Frontiers in Robotics and AI},
  volume	= {12},
  year		= {2025},
  doi		= {10.3389/frobt.2025.1694123}
}

@InProceedings{	  Ruan2025HRI,
  author	= {Ruan, Tianshu and Ramesh, Aniketh and Stolkin, Rustam and
		  Chiou, Manolis},
  title		= {An Exploratory Study on Human-Robot Interaction Using
		  Semantics-Based Situational Awareness},
  booktitle	= {2025 IEEE International Conference on Systems, Man, and
		  Cybernetics (SMC)},
  pages		= {5954--5961},
  year		= {2025},
  doi		= {10.1109/SMC58881.2025.11342608}
}

@Article{	  Jiang2026Help,
  author	= {Jiang, Yanran and Paris, C{\'e}cile and Kuli{\'c}, Dana
		  and Tian, Leimin},
  title		= {Learning When a Robot Should Ask for Help: Adaptive
		  Intervention Requests in Human-Robot Teaming},
  journal	= {IEEE Robotics and Automation Letters},
  year		= {2026},
  note		= {Accepted for publication, October 2026},
  url		= {https://human-robot-teaming.github.io/}
}

@Article{	  Jia2026MultiUAV,
  author	= {Jia, Lesong and Alva, Kiran Shridhar and Li, Huao and
		  Hager, Werner and Romero, Lucia and Butler, Timothy Albert
		  and Lewis, Michael},
  title		= {Understanding Situation Awareness in Multi-{UAV}
		  Supervision: Effects of Environmental Complexity, Interface
		  Design, and Human--AI Differences},
  journal	= {International Journal of Human-Computer Interaction},
  volume	= {42},
  number	= {19},
  pages		= {16468--16490},
  year		= {2026},
  doi		= {10.1080/10447318.2026.2622580}
}

@Article{	  Attfield2026,
  author	= {Attfield, Richard and Croft, Elizabeth and Katuwandeniya,
		  Kavindie and Senaratne, Hashini and Kuli{\'c}, Dana},
  title		= {Flexible Language-Guided Event Detection for Multirobot
		  Supervision},
  journal	= {arXiv preprint arXiv:2612.03151},
  year		= {2026},
  eprint	= {2612.03151},
  archiveprefix	= {arXiv},
  primaryclass	= {cs.RO},
  url		= {https://arxiv.org/abs/2612.03151}
}
\end{document}